\documentclass[11pt,letterpaper]{article}
\usepackage[margin=1in]{geometry}
\usepackage[T1]{fontenc}
\usepackage{lmodern}
\usepackage[round]{natbib}
\usepackage{microtype}
\usepackage{amsmath,amssymb,amsthm,mathtools}
\usepackage{graphicx,booktabs,float,placeins,url}
\usepackage{xcolor}
\usepackage[font=small,labelfont=bf,labelsep=period]{caption}

\usepackage{amsmath,amsfonts,bm}

\def\eqref#1{equation~\ref{#1}}

\def\1{\bm{1}}

\DeclareMathAlphabet{\mathsfit}{\encodingdefault}{\sfdefault}{m}{sl}
\SetMathAlphabet{\mathsfit}{bold}{\encodingdefault}{\sfdefault}{bx}{n}

\usepackage[colorlinks=true,linkcolor=blue!50!black,citecolor=blue!50!black,urlcolor=blue!50!black]{hyperref}
\hypersetup{
  pdftitle={A Landscape Theory of Association: Paths and Choices in Representation Space},
  pdfauthor={Yancheng Li, Tieliang Gong, Yifei Zheng, Yong-Jin Liu},
  pdfkeywords={associative dynamics, cognitive modeling, representation geometry, energy landscapes, stochastic processes}
}

\theoremstyle{plain}
\newtheorem{theorem}{Theorem}
\newtheorem{proposition}[theorem]{Proposition}

\theoremstyle{definition}

\newtheorem{assumption}[theorem]{Assumption}
\theoremstyle{remark}

\title{\bfseries A Landscape Theory of Association:\\
  Paths and Choices in Representation Space}

\author{Yancheng Li$^{1}$ \quad Tieliang Gong$^{1,*}$ \quad Yifei Zheng$^{2}$ \quad Yong-Jin Liu$^{3}$\\[0.4em]
  \normalsize $^{1}$Xi'an Jiaotong University\\
  \normalsize $^{2}$University of California, San Diego\\
  \normalsize $^{3}$Tsinghua University\\[0.3em]
  \small $^{*}$Correspondence: \texttt{adidasgtl@gmail.com}}
\date{}
\begin{document}
\maketitle

\begin{abstract}
Association enables a cue to activate related representations, supporting memory retrieval and flexible reasoning. Understanding this process requires explaining both how an association unfolds and why one destination is selected over alternatives. However, descriptions based solely on representational similarity or energy barriers do not jointly explain these two aspects. We develop a landscape model in which modes of a representation density define associative states and calibrated gradient diffusion connects their basins. Our model separates three quantities: fixed-duration reference-tube probabilities, governed by the full Onsager--Machlup action; the weak-noise scale of direct escape, determined by exit barriers; and next-state choice, obtained by normalizing competing exit rates. By doing so, the framework links the representation landscape to associative paths and destination choices, revealing how local curvature shapes reference-tube preference and how competition among accessible destinations governs selection. We test these predictions across controlled benchmarks and real-language representations. On controlled benchmarks, simulations confirm barrier-governed escape and competing-exit scaling, an independent moving-tube PDE recovers the full Onsager--Machlup path ordering where quadratic truncation misidentifies the winning path, and a fixed-center weight intervention reverses the dominant destination. In anisotropic landscapes learned from natural text, direct multi-noise simulations in a 24D contextual space confirm a persistent curvature-driven choice reversal beyond barrier-only predictions, while the density-derived score of a 300D co-occurrence landscape reduces conditional perplexity by $11.3\%$--$15.6\%$ on held-out human free association over matched similarity-and-frequency baselines. Together, these results quantitatively connect landscape geometry to associative paths, escape scales, and next-state choice, bridging stochastic theory, learned representations, and human association.
\end{abstract}

\section{Introduction}
\label{sec:introduction}
An association cue rarely has a single inevitable response. It can bring several memories or concepts to mind, and the tendency to move from one concept to another need not be symmetric. Free association norms depict this structure as a distribution of responses conditioned on a cue \citep{nelson2004,dedeyne2019}. A process model of association must therefore go beyond identifying similar representations. It must define the states between which association occurs, characterize the paths that connect them, and explain how competing destinations give rise to a particular choice.

\begin{figure}[t]
\centering
\includegraphics[width=\linewidth]{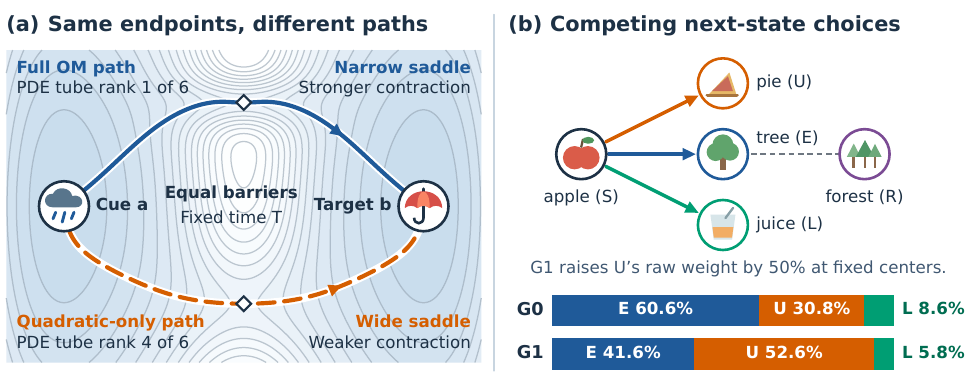}
\caption{\textbf{Overview of the landscape mechanisms tested in this paper.}
(a)~At fixed duration $T$, two channels have equal saddle barriers ($0.3669$) but a $7.59\times$ transverse curvature contrast. The full Onsager--Machlup action selects the reference path through the narrow upper channel (PDE tube rank 1 of 6), whereas its quadratic-only truncation selects the path through the wide lower channel (rank 4 of 6).
(b)~With all component centers and covariances fixed, increasing the unnormalized weight of $U$ by $50\%$ shifts competing exit barriers and reverses the dominant first exit from $E$ ($60.6\%$) to $U$ ($52.6\%$). Bars show simulated first-exit shares among saddle-verified direct neighbors $\{E,U,L\}$ at the middle noise level (Section~\ref{sec:experiments}). Nonadjacent $R$ receives no direct exits. Icons in both panels are illustrative.}
\label{fig:intro_schematic}
\end{figure}

Existing methods provide different parts of this account. Semantic networks describe relations between concepts and support spreading activation or random-walk models of retrieval  \citep{collins1975}. Distributed representations provide coordinates in which semantic relationships can be measured \citep{mikolov2013,radford2021}. Associative-memory models identify stored patterns with stable states of an energy function \citep{hopfield1982,ramsauer2021}. However, these works leave unresolved how to specify a continuous probability law over trajectories between representations: distance alone does not determine the intervening route, nor does attractor depth explain how multiple possible exits compete.

To address this gap, we model association as stochastic motion on a potential landscape derived from a distribution over representations. Given a smooth density $p$, we define the potential by $\Phi=-D_0\log p+C$, with a fixed calibration scale $D_0 >0 $. The non-degenerate modes of $p$ then correspond to stable equilibria of the induced gradient flow, while isotropic noise enables transitions between their basins of attraction. The density alone does not specify a unique stochastic process: gradient drift and isotropic diffusion are explicit modeling choices. These choices turn a static representation distribution into a dynamical model that yields precise and testable predictions about transition paths, escape behavior, and destination choices (Figure~\ref{fig:intro_schematic}).

Interpreting these predictions requires distinguishing three related but mathematically different questions. The likelihood of a trajectory over a prescribed duration is a fixed-time, fixed-noise small-tube problem; escape from a metastable basin is a free-time, weak-noise problem; and selection of the next basin is a competing-exit problem that requires normalization across directly accessible destinations. Because these questions involve different limiting regimes and normalizations, their associated quantities are not interchangeable. In particular, a finite-time path action cannot serve as an unrestricted free-time transition cost, and an escape barrier alone does not define an association probability. Paths, escape rates, and destination choices must therefore be derived from the same landscape while being analyzed as distinct observables.

Our framework organizes the problem in the order in which its objects are constructed:

\[
\begin{gathered}
\text{density} \ \longrightarrow\ 
\text{potential and basins} \longrightarrow\ 
\left\{
\begin{array}{l}
\text{fixed-time path probabilities,} \\
\text{direct exit rates and destination choices.}
\end{array}
\right.
\end{gathered}
\]

For paths, the Onsager--Machlup (OM) functional includes a divergence correction that measures local contraction of the drift. For escape, the Freidlin--Wentzell (FW) action gives a basin-restricted barrier. For choice, Eyring--Kramers (EK) theory provides local rate corrections, and normalizing the rates over directly accessible destinations yields a conditional distribution.

The contributions of this paper are threefold:
\begin{itemize}
    \item  We construct a calibrated potential $\Phi_p = -D_0\log p + C$ and reversible gradient diffusion directly from a representation density (Section~\ref{sec:theory}), establishing a one-to-one correspondence between non-degenerate density modes and stable associative attractors while cleanly separating dimensionless landscape geometry from runtime noise scale. For anisotropic Gaussian mixtures, this construction links global saddle barriers and curvatures directly to component-level Mahalanobis and volume structure.

    \item  We isolate fixed-duration reference-tube probabilities (full Onsager--Machlup), free-time weak-noise escape (Freidlin--Wentzell), and finite-noise competitive choice (normalized Eyring--Kramers) as distinct limiting regimes. This separation yields falsifiable predictions absent from static similarity or barrier-only heuristics: along-path curvature can invert fixed-time tube rankings even at equal barriers, while competing exit odds cancel source-well depth, depend strictly on saddle-mediated basin adjacency, and can be reversed at finite noise by saddle curvature prefactors.

    \item  On three controlled 2D landscapes (Section~\ref{sec:experiments}), we isolate each regime quantitatively---recovering barrier-rate scaling, verifying full-OM tube ordering via an independent PDE solver, and demonstrating a fixed-center energy intervention that reverses the dominant destination. Extending the framework to anisotropic landscapes learned from a text-disjoint split of WikiText-103 (Section~\ref{sec:real_validation}), direct 24D simulations confirm a persistent curvature-driven choice reversal and inverse-noise scaling beyond barrier-only predictions, while a 300D co-occurrence landscape establishes anisotropy-dominated direct barriers and its density-derived score delivers zero-tuning conditional perplexity gains on held-out human free association.
\end{itemize}

\section{Related Work}
\label{sec:related_work}

\paragraph{Semantic association and associative memory.}
Free-association norms define a directed conditional distribution over responses \citep{nelson2004,dedeyne2019}. 
Spreading activation, semantic foraging, and network random walks model retrieval over discrete relations \citep{collins1975,hills2012,austerweil2012,abbott2015}, while distributional representations predict association from corpus geometry \citep{mikolov2013,cattle2017,rodriguez2020}.
These methods provide strong endpoint and graph baselines, but they do not determine a continuous law over intermediate routes.  
Hopfield and dense associative memories instead identify memories with attractors of an energy function \citep{hopfield1982,krotov2016,ramsauer2021}; cognitive landscape models use related ideas to quantify switching between fitted neural states \citep{ueltzhoeffer2015,ye2023}. 
Our target is complementary: a representation-to-probability calculus in which local geometry ranks routes, basin topology identifies direct competitors, and relative exit rates normalize their choices.
In high-dimensional learned representations, this distinction also separates static endpoint readouts induced by anisotropic component densities from full-field exit dynamics across saddle-connected basins; we evaluate both explicitly in Section~\ref{sec:real_validation}.

\paragraph{Learning and using a representation landscape.}
Energy-based learning, score matching, and noise-contrastive estimation provide ways to estimate unnormalized densities or their gradients \citep{lecun2007,hyvarinen2005,gutmann2010}; score-based generative models then use $\nabla\log p$ to construct stochastic samplers \citep{song2019,song2021}.
Given a sufficiently regular density or score, we instead hold the calibrated landscape fixed and ask which attractors, routes, barriers, and exits its induced diffusion predicts.  
This use requires stable basin topology; it does not assume that a high-dimensional learned representation automatically supplies such topology.  
It also yields a non-circular test: learn the landscape without association responses and evaluate its predictions on held-out behavior \citep{jones2015}.

\paragraph{Path probabilities and metastable transitions.}
The fixed-time layer specializes the classical Onsager--Machlup small-tube functional \citep{onsager1953,cugliandolo2017}.
The free-time weak-noise layer uses the Freidlin--Wentzell quasipotential and minimum-action theory \citep{freidlin1998,e2004}, while competing Eyring--Kramers rates add curvature prefactors and normalization over direct exits \citep{bovier2004,lelievre2025}.
These theories are classical; our contribution is their unified decomposition for association, together with explicit boundaries between them.
In particular, a quadratic discretization can omit the divergence correction and change a fixed-time path mode \citep{dutra2014}, and the full Onsager--Machlup action is not a valid unrestricted free-time cost.
Closest to our fixed-time computation, \citet{raja2025} use scores and the Onsager--Machlup action for molecular transition paths.  
We connect that route object to two additional observables---metastable transition scale and normalized choice---without treating the three as one generic action.

\section{Theory: From Stochastic Dynamics to Association Probabilities}
\label{sec:theory}
Let $\mathcal Z=\mathbb R^d$ be a representation space with a specified Euclidean coordinate system. The latent state can be described by the It$\hat{o}$ SDE 
\begin{equation}
\label{eq:sde}
dX_t=-\nabla\Phi(X_t)\,dt+\sqrt{2D}\,dW_t,
\quad X_0=x_0,\, D>0,
\end{equation}
where $\Phi: \mathbb{R}^d \rightarrow \mathbb R$ is the  cognitive potential, $W_t$  is a standard $d$-dimensional Wiener Process, and $D$ is a scalar diffusion coefficient controlling the noise strength. 

\begin{assumption}[Regularity and well-posedness]
\label{ass:well_posedness}
Let $\Phi\in C^3(\mathbb R^d)$. For every $D>0$, the diffusion in Eq.~(\ref{eq:sde}) is nonexplosive. A sufficient condition is that, for each $D>0$, there exist a function $\mathcal V_D\in C^2(\mathbb R^d;[1,\infty))$ with compact sublevel sets and a constant $c_D<\infty$ such that
\begin{equation}
\mathcal L_D\mathcal V_D(x) \le c_D\mathcal V_D(x),
\qquad x\in\mathbb R^d,
\end{equation}
where
$\mathcal L_D f = -\nabla\Phi\cdot\nabla f+D\Delta f.$
\end{assumption}
The $C^3$ regularity gives a locally Lipschitz drift and the derivatives required for Onsager--Machlup analysis; together with nonexplosion, verifiable by the stated Lyapunov criterion, it yields a unique global strong solution.

\subsection{Finite-time Path Probabilities and the Onsager--Machlup Action}
\label{sec:om_paths}
Within the stochastic dynamics in Eq.~(\ref{eq:sde}), we study how an association can unfold from state $a$ to state $b$ over a prescribed duration $T$. We compare candidate association paths by representing each as a time-parameterized reference path and measuring the probability that the diffusion remains within a small tube around it. Comparing these probabilities as the common tube radius tends to zero gives path preference a precise probabilistic meaning, since an individual diffusion trajectory has zero probability.  Write $\mu=-\nabla\Phi$ and define $\Gamma_{a,b}^T=\{\gamma\in H^1([0,T];\mathbb R^d): \gamma(0)=a,\gamma(T)=b\}$. For each $\gamma \in \Gamma_{a,b}^T$, let  $B_\varepsilon(\gamma)=\{\sup_{t\le T}\|X_t-\gamma(t)\|<\varepsilon\}$ and denote by $\mathbb{P}_a$ the law of Eq.~(\ref{eq:sde}) initialized at $X_0 = a$.

\begin{theorem}[Onsager--Machlup path comparison]
\label{thm:om_characterization}
Fix $T>0$ and $D>0$. Under Assumption~\ref{ass:well_posedness}, for every $\gamma,\eta\in\Gamma_{a,b}^T$, the uniform-tube probability ratio satisfies
\begin{equation}
\label{eq:om_tube_ratio}
\lim_{\varepsilon\downarrow0}
\frac{\mathbb P_a\!\left(B_\varepsilon(\gamma)\right)}{\mathbb P_a\!\left(B_\varepsilon(\eta)\right)}
= \exp\left(-S_{\mathrm{OM},D}^{T}[\gamma] + S_{\mathrm{OM},D}^{T}[\eta]
\right),
\end{equation}
where
\begin{equation}
\label{eq:om_action}
\begin{aligned}
S_{\mathrm{OM},D}^{T}[\gamma]
&=
\int_0^T
\left[
\frac{1}{4D}
\left\|
\dot\gamma(t)-\mu(\gamma(t))
\right\|^2
\right.
\left.{}+
\frac12\nabla\!\cdot \mu(\gamma(t))
\right]dt \\
&=
\frac{1}{4D}
\int_0^T
\left\|
\dot\gamma(t)+\nabla\Phi(\gamma(t))
\right\|^2dt
{}-
\frac12
\int_0^T
\Delta\Phi(\gamma(t))\,dt,
\end{aligned}
\end{equation}
\end{theorem}

Theorem \ref{thm:om_characterization} establishes a direct ordering of candidate association paths: a smaller OM action corresponds to a larger asymptotic tube probability. Therefore, whenever the action reaches the minimum, any 
$\gamma_{\mathrm{OM}}^*
\in
\arg\min_{\gamma\in\Gamma_{a,b}^{T}}
S_{\mathrm{OM},D}^{T}[\gamma]$
is a most-probable reference path from $a$ to $b$ in the small-tube sense. In this way, the probabilistic problem of comparing finite-time association routes is reduced to a variational problem over $\Gamma_{a,b}^T$. Eq.~(\ref{eq:om_action}) further explains how the dynamics rank these routes. The quadratic term penalizes deviations from the deterministic drift, whereas the divergence term captures the local contraction or expansion of nearby stochastic trajectories. For the gradient drift $\mu = -\nabla \Phi$, the latter becomes $-\Delta\Phi/2$, hence holding the drift-mismatch term fixed, regions with positive $\Delta\Phi$ lower the action. Finite-time path preference in this small-tube sense therefore depends on the geometry encountered along the entire path, rather than only on endpoint distance or barrier height. Appendix~\ref{app:om_derivation} provides the technical small-tube result and verifies the coefficients through Girsanov’s formula, while the precise relation to the fixed-endpoint action of \citet{raja2025} is derived in Appendix~\ref{app:raja_comparison}.

\subsection{Weak-Noise Transition Costs}
\label{sec:fw_cost}
The OM action in Section~\ref{sec:om_paths} ranks paths in the small-tube sense at fixed $T$ and $D$ but is not an unrestricted free-time transition cost: waiting near a non-degenerate minimum before transitioning accumulates a negative divergence contribution, so its free-time infimum is generally $-\infty$ (Appendix~\ref{app:fw_properties}). We therefore define the fixed-horizon endpoint cost $C_{\mathrm{OM},D}^{T}(a,b):=\inf_{\gamma\in\Gamma_{a,b}^{T}}S_{\mathrm{OM},D}^{T}[\gamma]$, which retains the finite-noise divergence correction and characterizes the most-probable association paths discussed above.

For the weak-noise statements below, we additionally assume that, for every finite $T$, the family $\{X^D\}_{D\downarrow0}$ satisfies a good Freidlin--Wentzell large-deviation principle on $C([0,T];\mathbb R^d)$ with speed $(2D)^{-1}$ and rate functional $I_T$. This condition is separate from Assumption~\ref{ass:well_posedness}: nonexplosion ensures global well-posedness, whereas the large-deviation principle also requires exponential tightness of the small-noise family.

To quantify transition difficulty when the duration is not prescribed, we instead use the Freidlin--Wentzell (FW) action
\begin{equation}
\label{eq:fw_action}
I_T[\gamma]
:=
\frac12
\int_0^T
\left\|
\dot\gamma(t)+\nabla\Phi(\gamma(t))
\right\|^2dt.
\end{equation}
For each fixed path and duration,
\begin{equation}
\label{eq:om_fw_relation}
2D\,S_{\mathrm{OM},D}^{T}[\gamma]
=
I_T[\gamma]
-
D\int_0^T
\Delta\Phi(\gamma(t))\,dt.
\end{equation}
For fixed $\gamma$ and $T$, Eq.~(\ref{eq:om_fw_relation}) makes $I_T$ the leading weak-noise term; it does not justify interchanging $D\to0$ with unrestricted minimization over $T$. Appendix~\ref{app:discretization} treats the Euler--Maruyama joint-density objective.

Minimizing the FW action over both paths and durations defines the directed transition cost
\begin{equation}
\label{eq:quasipotential}
V(a,b)
:=
\inf_{T>0}
\inf_{\gamma\in\Gamma_{a,b}^{T}}
I_T[\gamma]. 
\end{equation}
With $\Phi$ fixed as $D$ varies, $V$ is noise-independent and enters the leading large-deviation exponent as $V/(2D)$.

\begin{proposition}[Properties of the unrestricted transition cost]
\label{prop:fw_cost_properties}
For any $a,b,c\in\mathbb R^d$:
\begin{enumerate}
    \item $V(a,b)\ge 0$ and $V(a,a)=0$;
    \item $V(a,c)\le V(a,b)+V(b,c)$;
    \item If the deterministic relaxation initialized at $a$ converges
    to $b$, then $V(a,b)=0$.
\end{enumerate}
Consequently, $V$ is directed and need not be symmetric.
\end{proposition}

The endpoint cost $V(a,b)$ ranges over paths that may cross intermediate basins. Next-state choice is governed by first exits through the competing boundary channels of the source basin. Let $\mathcal B_a$ be the deterministic basin of a local minimum $a$. For a direct neighbor $b$, let $\Sigma_{ab}\subset\partial\mathcal B_a$ be the boundary exit channel toward $\mathcal B_b$. Let $\Gamma_{a,\Sigma_{ab}}^T$ contain the $H^1$ paths from $a$ to $\Sigma_{ab}$. The direct-exit cost is
\begin{equation}
\label{eq:direct_exit_cost}
V_{\mathrm{dir}}(a,b)
:=
\inf_{T>0}
\inf_{\substack{
\gamma\in\Gamma_{a,\Sigma_{ab}}^T\\
\gamma([0,T))\subset\mathcal B_a
}}
I_T[\gamma].
\end{equation}

\begin{proposition}[Direct-exit barrier]
\label{prop:direct_exit_cost}
Let $a$ and $b$ be neighboring non-degenerate minima. Suppose an isolated index-one saddle $s_{ab}$ minimizes $\Phi$ on both $\Sigma_{ab}$ and $\Sigma_{ba}$ and has descending branches to $a$ and $b$. Then
\begin{equation}
\label{eq:gradient_barrier}
\begin{aligned}
V_{\mathrm{dir}}(a,b)
&=
2\bigl(\Phi(s_{ab})-\Phi(a)\bigr),
\\
V_{\mathrm{dir}}(b,a)
&=
2\bigl(\Phi(s_{ab})-\Phi(b)\bigr).
\end{aligned}
\end{equation}
\end{proposition}
The shared saddle fixes the crossing height, while the source-well depths make the direct-exit costs directional.
Proofs appear in Appendix~\ref{app:fw_properties}.

\subsection{From Transition Costs to Association Probabilities}
\label{sec:association_probability}

Direct-exit costs set the weak-noise scales of competing transition rates. Let $\mathcal M$ be a finite collection of non-degenerate local minima of $\Phi$, interpreted as metastable association states. For each $a\in\mathcal M$, let $\emptyset\neq\mathcal C(a) \subseteq\mathcal M\setminus\{a\}$ denote its direct-exit competitor set. Each $b\in\mathcal C(a)$ has an exit channel $\Sigma_{ab}$ with cost $V_{\mathrm{dir}}(a,b)$ defined in Eq.~(\ref{eq:direct_exit_cost}).

Under the metastable conditions of Appendix~\ref{app:association_probability}, the aggregate rate through the channels to $b$ takes the form
\begin{equation}
\label{eq:metastable_rate}
k_D(a,b)
=
\kappa_{ab}(D)
\exp\left(
-\frac{V_{\mathrm{dir}}(a,b)}{2D}
\right),
\qquad b\in\mathcal C(a),
\end{equation}
where $\kappa_{ab}(D)>0$ is subexponential in $1/D$:
$\lim_{D\to0}2D\log\kappa_{ab}(D)=0.$

The barrier sets the exponential scale; the prefactor collects local geometric contributions from the source well and exit saddles \citep{bovier2004,lelievre2025}.

Normalizing these direct rates gives the next-state association probability
\begin{equation}
\label{eq:association_from_rates}
P_D^{\mathrm{assoc}}(b\mid a)
:=
\frac{k_D(a,b)}
{\sum_{c\in\mathcal C(a)}k_D(a,c)}.
\end{equation}
If $\mathcal C(a)$ contains every direct exit, this is the reduced jump process's next-state law; otherwise, it is conditional on exit through $\mathcal C(a)$.

\begin{proposition}[Normalized weak-noise association law]
\label{prop:association_probability}
Let $\mathcal C(a)$ be nonempty and finite, and suppose that its direct rates satisfy Eq.~(\ref{eq:metastable_rate}). Define
$
V_{\min}^{\mathrm{dir}}(a)
:=
\min_{c\in\mathcal C(a)}
V_{\mathrm{dir}}(a,c).
$
Then
\begin{equation}
\label{eq:association_rate_form}
P_D^{\mathrm{assoc}}(b\mid a)
=
\frac{
\kappa_{ab}(D)
\exp[-V_{\mathrm{dir}}(a,b)/(2D)]
}{
\sum_{c\in\mathcal C(a)}
\kappa_{ac}(D)
\exp[-V_{\mathrm{dir}}(a,c)/(2D)]
},
\end{equation}
and
\begin{equation}
\label{eq:association_ldp}
\lim_{D\to0}
\left[
-2D\log P_D^{\mathrm{assoc}}(b\mid a)
\right]
=
V_{\mathrm{dir}}(a,b)
-
V_{\min}^{\mathrm{dir}}(a).
\end{equation}
\end{proposition}

Each barrier sets a direct rate's exponential scale; its excess over the lowest competing barrier sets the logarithmic scale of next-state choice. The corresponding prefactor-free choice rule is
\begin{equation}
\label{eq:association_softmax}
\widehat P_D(b\mid a)
=
\frac{
\exp[-V_{\mathrm{dir}}(a,b)/(2D)]
}{
\sum_{c\in\mathcal C(a)}
\exp[-V_{\mathrm{dir}}(a,c)/(2D)]
}.
\end{equation}
With the potential held fixed, $D$ controls how sharply this distribution concentrates on low-barrier exits. Curvature prefactors refine its finite-noise calibration, as tested in Section~\ref{sec:s3}.

\subsection{Learning the Potential and Identifying Association Attractors}
\label{sec:potential_learning}
We now derive $\Phi$ from a representation density and identify its non-degenerate modes as stable, basin-level association states. Let $p\in C^3(\mathbb R^d)$ be a strictly positive probability density with respect to Lebesgue measure in the Euclidean coordinates fixed in Section~\ref{sec:theory}, and let $D_0>0$ be a calibration scale.

\begin{proposition}[Density--potential--score correspondence]
\label{prop:density_potential}
Define
\begin{equation}
\label{eq:density_potential_relation}
\Phi_p(z)=-D_0\log p(z)+C,
\end{equation}
and suppose that $\Phi_p$ satisfies Assumption~\ref{ass:well_posedness}. At noise level $D=D_0$,  the diffusion in Eq.~(\ref{eq:sde})  is reversible with invariant density $p$, and its drift is $-\nabla\Phi_p(z)=D_0\nabla\log p(z)$.
Conversely, Eq.~(\ref{eq:density_potential_relation}) is, up to the constant $C$, the unique gradient potential whose diffusion at scale $D_0$ is reversible with invariant density $p$.

If $\Phi_p$ is held fixed and $Z_p(D):=\int_{\mathbb R^d}p(z)^{D_0/D}\,dz<\infty$,
then the reversible invariant density at runtime noise level $D$ is $\pi_D(z)=Z_p(D)^{-1}p(z)^{D_0/D}$.
\end{proposition}

This construction separates landscape geometry from dynamical scale. The density $p$ determines the dimensionless landscape $\Phi_p/D_0=-\log p+\mathrm{constant}$, where $D_0$ sets the drift and barrier scales. Varying $D_0$ rescales the drift speed and barrier heights without changing critical points, gradient-flow orbits, or basins; at fixed $D_0$, the ratio $D_0/D$ controls stationary tempering.

A learned scalar energy  model instantiates the  construction directly:
\[
\begin{gathered}
\widehat p_\psi(z)\propto e^{-E_\psi(z)},
\qquad
\Phi_\psi(z)=D_0E_\psi(z),
\\
\mu_\psi(z)=-D_0\nabla E_\psi(z)=D_0s_\psi(z),
\end{gathered}
\]
where $s_\psi=-\nabla E_\psi$ approximates $\nabla\log p$.
Noise-contrastive estimation and score matching provide standard ways to learn $E_\psi$ or its gradient \citep{gutmann2010,hyvarinen2005}.
The scalar-energy parameterization ensures that the learned drift is conservative; a directly parameterized score field must satisfy the same condition for the potential and barrier theory to apply.

\begin{proposition}[Representation modes are association attractors]
\label{prop:modes_attractors}
Under the conditions of Proposition~\ref{prop:density_potential}, a point $m$ is a non-degenerate local maximum of $p$ if and only if it is a non-degenerate local minimum of $\Phi_p$. At such a point, $\nabla^2\Phi_p(m)=-(D_0/p(m))\nabla^2p(m)\succ0$; hence $m$ is a locally exponentially stable equilibrium of $\dot z=-\nabla\Phi_p(z)=D_0\nabla\log p(z)$.
\end{proposition}

We therefore define the population-level association attractors as
\begin{equation}
\label{eq:association_attractors}
\mathcal M_p := \left\{
m\in\mathbb R^d: \nabla p(m)=0,\ 
\nabla^2p(m)\prec0
\right\}.
\end{equation}
If $s$ is a relevant saddle on a direct exit from the basin of $m$, then
\begin{equation}
\label{eq:density_barrier_relation}
\Phi_p(s)-\Phi_p(m) = D_0\log\frac{p(m)}{p(s)}.
\end{equation}
Equation~(\ref{eq:density_barrier_relation}) provides a direct link between representation geometry and transition difficulty: density modes define the states, gradient-flow basins organize them, and mode-to-saddle density drops determine their weak-noise barriers.

For the transition theory, we select a finite subset $\mathcal A_p\subset\mathcal M_p$ whose relevant basins are separated by positive barriers through non-degenerate index-one saddles.  Their saddle-mediated adjacency defines the direct competitor set $\mathcal C(a)$. On this state space, the OM functional ranks fixed-duration paths in the small-tube sense, the FW action determines direct-exit costs, and normalized Eyring--Kramers rates determine next-state choice over $b\in\mathcal C(a)$. The learned density thereby supplies a unified phase portrait, barrier hierarchy, and probabilistic choice law for association.

In particular, when $p(z) = \sum_k \pi_k\,\mathcal{N}(z;\mu_k,\Sigma_k)$ is an anisotropic Gaussian mixture with frequency-weighted priors $\pi_k \propto f_k^\alpha$ (including the unweighted case $\alpha=0$), each weighted component log-density decomposes additively, up to a component-independent constant, into a prior weight $\alpha\log f_k$, a direction-sensitive Mahalanobis quadratic $-\tfrac{1}{2}(z-\mu_k)^\top\Sigma_k^{-1}(z-\mu_k)$, and a local volume term $-\tfrac{1}{2}\log|\Sigma_k|$. Across the full mixture, these same anisotropic parameters shape saddle barriers and transverse curvatures that govern stochastic exit dynamics (Sections~\ref{sec:experiments} and~\ref{sec:real_24d_sde}), while locally inducing geometry-derived endpoint scores for high-dimensional behavioral generalization (Section~\ref{sec:real_300d_human}).

\section{Controlled Verification of the Three Regimes}
\label{sec:experiments}

The theory in Section~\ref{sec:theory} isolates three distinct dynamical observables: barriers govern free-time escape scales (Section~\ref{sec:exp_s1}), the full Onsager--Machlup action orders fixed-time reference tubes (Section~\ref{sec:exp_s2}), and normalized direct-exit rates govern next-state choice over saddle-defined neighbors (Section~\ref{sec:exp_s3}). We test each mechanism on a controlled 2D landscape designed to discriminate it without model mismatch, deferring full protocols, event ledgers, and sensitivity checks to Appendices~\ref{app:s1}--\ref{app:s3}.

\subsection{Barrier Scaling of Free-Time Escape Rates}
\label{sec:exp_s1}\label{sec:s1}

\begin{figure}[t]
\centering
\includegraphics[width=\linewidth]{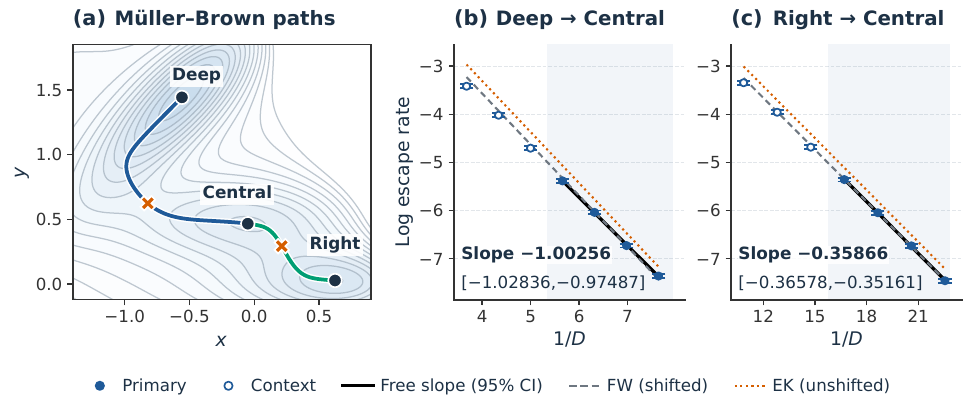}
\caption{\textbf{Free-time escape geometry and barrier scaling.} (a)~Scaled M\"uller--Brown potential with minima (circles), index-one saddles (crosses), and minimum-energy paths for the deep-to-central and right-to-central exits. (b,c)~Estimated natural-log escape rates $\log \hat{k}_D$ against $1/D$. Filled points enter the prespecified four-point primary fit; open points show higher-noise behavior. Black lines show unconstrained-slope fits; dashed lines fix the slope at $-\Delta\Phi$; dotted curves show unshifted Eyring--Kramers predictions. Across barriers differing by nearly a factor of three, fitted slopes recover $-\Delta\Phi$ within $5.45\%$ and $0.14\%$.}
\label{fig:s1_mb}
\end{figure}

For gradient diffusion, Eqs.~(\ref{eq:gradient_barrier}) and~(\ref{eq:metastable_rate}) predict $\log k_D = \log \kappa(D) - \Delta\Phi/D$, so the leading slope against $1/D$ is $-\Delta\Phi$. On the nonseparable scaled M\"uller--Brown landscape, the deep-to-central and right-to-central exits span a nearly threefold contrast in barrier height ($1.060347$ vs.\ $0.359178$). Across $33{,}600$ primary Euler--Maruyama trajectories (eight independent batches per noise level across seven noise levels), cause-specific log escape rates exhibit tight linear scaling in $1/D$ ($R^2 = 0.99975$ and $0.99984$; Figure~\ref{fig:s1_mb}). Unconstrained weighted fits over the four prespecified lowest-noise points yield slopes of $-1.00256$ and $-0.35866$, recovering $-\Delta\Phi$ within $5.45\%$ and $0.14\%$, respectively. The right-exit 95\% batch-bootstrap interval directly covers theory, while both half-step refinement and thermally dispersed harmonic initialization remain within the prespecified $10\%$ equivalence margin and shift the slightly shallower deep-exit estimate closer to the asymptotic barrier slope (Appendix~\ref{app:s1}).

\subsection{Equal Barriers, Unequal Fixed-Time Path Probabilities}
\label{sec:exp_s2}\label{sec:s2}

\begin{figure}[!t]
\centering
\includegraphics[width=\linewidth]{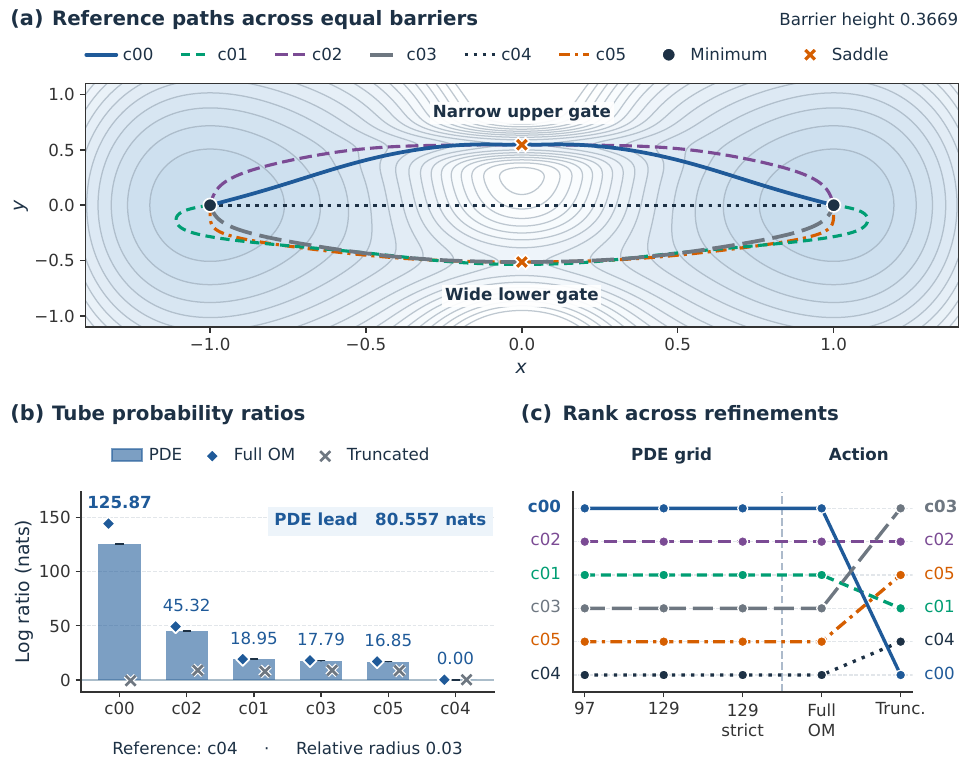}
\caption{\textbf{An action-independent moving-tube PDE selects the full-OM reference path.} (a)~Six prespecified fixed-endpoint reference paths on the equal-barrier landscape ($\Delta\Phi=0.3669$; $7.59\times$ transverse curvature contrast); full OM selects upper-channel \texttt{c00}, whereas its quadratic-only truncation selects lower-channel \texttt{c03}. (b)~Backward-Kolmogorov log tube-probability ratios at $\varepsilon/\|b-a\|=0.03$ relative to straight path \texttt{c04}; diamonds and crosses mark the full and truncated zero-radius limits. (c)~The PDE order $\texttt{c00} > \texttt{c02} > \texttt{c01} > \texttt{c03} > \texttt{c05} > \texttt{c04}$ persists across grid and solver-tolerance refinements, matching full OM exactly while truncation predicts a different winner and ranking. Ensemble channel-use fractions appear in Appendix~\ref{app:s2}, Table~\ref{tab:s2_route_ensemble}.}
\label{fig:s2_candidate_completeness}
\end{figure}

To isolate the Onsager--Machlup divergence term, we construct an analytic two-well landscape whose upper and lower saddles have identical barrier heights ($0.3669$) but a $7.59\times$ contrast in stable-direction curvature. Equal barriers eliminate weak-noise exponential preference, putting the full OM action and its quadratic-only truncation into direct conflict at $T = 3\tau = 8.5730$ and $D = 0.117397$: full OM selects upper-channel \texttt{c00}, whereas truncation selects lower-channel \texttt{c03}. Augmenting these with four smooth alternatives yields a frozen six-path candidate set adjudicated by an action-independent backward-Kolmogorov PDE on a moving absorbing tube.

At the smallest relative radius $\varepsilon/\|b-a\| = 0.03$, the PDE recovers the complete six-path full-OM ordering $\texttt{c00} > \texttt{c02} > \texttt{c01} > \texttt{c03} > \texttt{c05} > \texttt{c04}$ across every audited grid and tolerance refinement, whereas truncation predicts $\texttt{c03} > \texttt{c02} > \texttt{c05} > \texttt{c01} > \texttt{c04} > \texttt{c00}$ (Figure~\ref{fig:s2_candidate_completeness}). The PDE winner leads its nearest competitor by $80.557$~nats---nearly three orders of magnitude above twice the tracked numerical sensitivity ($0.081$~nats)---and linear/quadratic zero-radius fits for \texttt{c00} vs.\ \texttt{c04} yield $140.283$ and $142.703$ toward the full-OM limit $144.434$ (vs.\ truncated $-0.837$). Confirming the theoretical separation between reference-tube modes and path ensembles, direct SDE simulations on the same landscape show that most selected transitions use the wider lower channel ($34.27\%$ upper-channel share for first arrival by $64T$ and $34.31\%$ for terminal conditioning at $T$, while \texttt{c00} spends $7.707$ time units near the upper saddle versus a median $0.082$ among upper-channel terminal trajectories; Appendix~\ref{app:s2}, Table~\ref{tab:s2_route_ensemble}).

\subsection{Topology and Barrier Differences Govern Next-State Choice}
\label{sec:exp_s3}\label{sec:s3}

\begin{figure}[t]
\centering
\includegraphics[width=\linewidth]{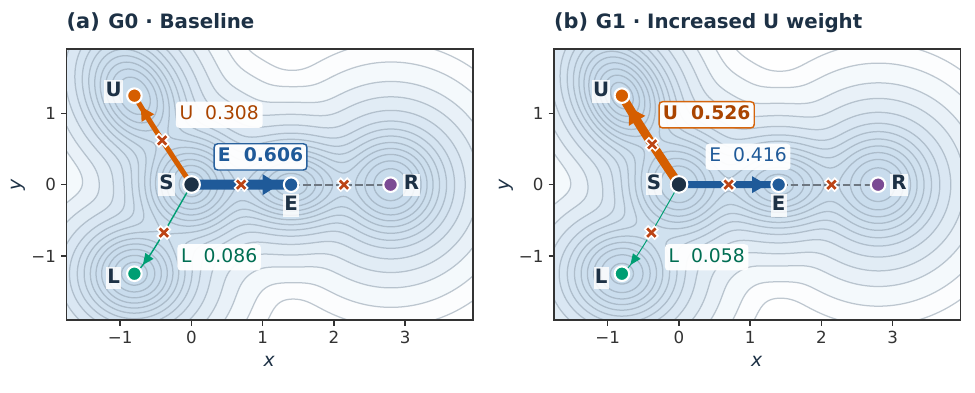}
\caption{\textbf{A fixed-center energy intervention reverses normalized next-state choice.} Contours show $G0$ (a) and $G1$ (b), with source $S$, direct basin neighbors $E,U,L$, and nonadjacent $R$ connected only to $E$. Arrow widths and labels give middle-noise first-exit probabilities on $\{E,U,L\}$ along saddle-verified edges. Multiplying only $U$'s unnormalized mixture weight by $1.5$ reverses the dominant exit from $E$ ($0.606$) to $U$ ($0.526$) with all component centers and covariances fixed; zero direct $S\to R$ exits occur among $160{,}000$ releases.}
\label{fig:s3_exit_graph}
\end{figure}

We next test competing-exit choice on a five-well anisotropic Gaussian-mixture landscape where saddle verification fixes the direct competitor set $\mathcal{C}(S) = \{E,U,L\}$, leaving $R$ adjacent only to $E$. Comparing baseline $G0$ against intervention $G1$---obtained by multiplying only $U$'s unnormalized weight by $1.5$ before renormalization while keeping every component center and covariance identical---separates barrier-mediated choice from center-distance rules. Across five shared noise levels and five independent approximate quasi-stationary (Fleming--Viot) release batches per cell ($160{,}000$ total releases), $159{,}983$ trajectories exit directly to $\{E,U,L\}$, $17$ are right-censored, and zero exit directly to nonadjacent $R$. Unconstrained fits of competing log-odds against $1/D$ ($U/E$, $L/E$ in $G0$; $E/U$, $L/U$ in $G1$) recover all four negative barrier differences within $4.42\%$, with every theoretical slope inside its 95\% whole-batch bootstrap interval (Appendix~\ref{app:s3}, Table~\ref{tab:s3_slopes}).

The fixed-center intervention reverses the dominant exit at middle noise from $E$ ($0.606$) to $U$ ($0.526$; Figure~\ref{fig:s3_exit_graph}) and increases $P_D(U\mid S)$ by $0.132$--$0.301$ across the noise grid (mean $+21.8$~pp, 95\% CI $[21.2, 22.2]$). Even against strong covariance-aware similarity controls fitted in posthoc leave-one-noise-level-out folds on the same direct set $\{E,U,L\}$ (Table~\ref{tab:s3_covariance_controls}), unfitted barrier-based FW and curvature-corrected EK both achieve lower macro NLL ($-0.01268$ and $-0.01700$ relative to the strongest control; lower in $5/10$ and $9/10$ cells) and reduce intervention-magnitude error by an order of magnitude ($1.19$ and $1.26$~pp MAE vs.\ $11.99$--$13.40$~pp). Independently computed EK prefactors further cut middle-noise Jensen--Shannon divergence by $95.4\%$ ($G0$) and $85.2\%$ ($G1$). Together, Sections~\ref{sec:exp_s1}--\ref{sec:exp_s3} establish that all three theoretical layers act quantitatively as predicted when the landscape is known---basin adjacency fixes competitors, barrier differences govern scaling, and curvature sharpens both path ordering and finite-noise choice (full audits in Appendix~\ref{app:s3}).

\begin{table}[t]
\centering
\caption{\textbf{Covariance-aware controls and landscape predictions.} NLL and JS are averaged over the ten landscape--noise conditions on $\{E,U,L\}$. Intervention MAE averages errors in $\Delta P(U)$ over the five noise levels in percentage points (pp); lower is better in all columns. Controls use posthoc leave-one-noise-level-out evaluation (full comparison in Appendix~\ref{app:s3_similarity_controls}).}
\label{tab:s3_covariance_controls}
\small
\begin{tabular}{lrrr}
\toprule
Model & NLL $\downarrow$ & JS $\downarrow$ & MAE (pp) $\downarrow$ \\
\midrule
Mahalanobis, shared & 0.917244 & 0.009766 & 13.405 \\
Mahalanobis, inverse-$D$ & 0.899088 & 0.005400 & 13.361 \\
Gaussian density, shared & 0.914090 & 0.008920 & 12.142 \\
Gaussian density, inverse-$D$ & 0.895159 & 0.004396 & 11.994 \\
\midrule
FW & 0.882475 & 0.001082 & \textbf{1.188} \\
EK & \textbf{0.878157} & \textbf{0.000053} & 1.259 \\
\bottomrule
\end{tabular}
\end{table}

\section{Empirical Validation in Real Language Representations}
\label{sec:real_validation}

Having verified each theoretical regime on controlled 2D benchmarks, we now demonstrate that the same landscape calculus scales to anisotropic Gaussian-mixture potentials learned directly from natural language. To evaluate direct stochastic dynamics without proxy approximations while testing large-vocabulary human generalization at high lexical coverage, we pair two complementary landscapes built from the exact same text-disjoint split of deduplicated WikiText-103 ($29{,}113$ unique normalized articles partitioned into $14{,}566$ and $14{,}547$ non-overlapping halves). Because FastText300 embeddings achieve $3.5\times$ higher Top-50 cosine recall on pool-valid human first responses than 24D contextual projections ($662$ vs.\ $188$ of $1{,}064$ in development), we deploy a 24D contextual landscape for direct, full-field multi-noise SDE verification (Section~\ref{sec:real_24d_sde}) and a 300D Woodbury co-occurrence landscape for certified barrier ablations and zero-tuning human holdout prediction (Section~\ref{sec:real_300d_human}; complete protocols and audit tables in Appendix~\ref{app:hp4_real_language}).

\subsection{24D Contextual Landscape: Certified Geometry and Curvature-Driven Reversals}
\label{sec:real_24d_sde}

\begin{figure}[t]
\centering
\includegraphics[width=\linewidth]{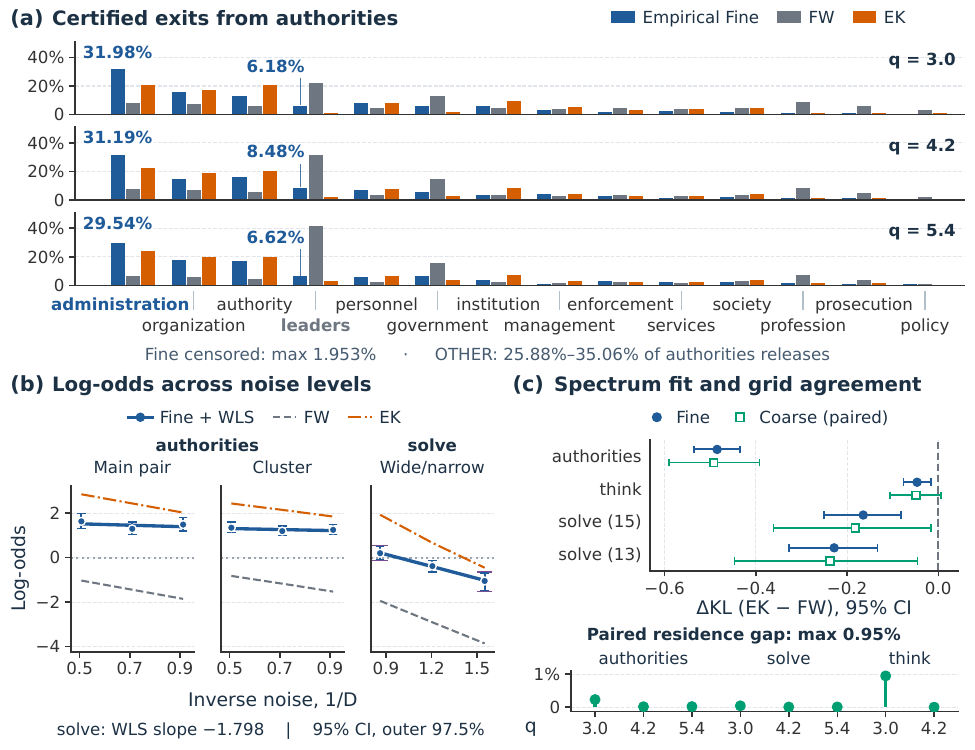}
\caption{\textbf{Direct multi-noise SDE confirmation of curvature-driven choice reversals in the 24D contextual landscape.} (a)~Certified-spectrum exit probabilities for \texttt{authorities} comparing empirical Fine SDE trajectories against barrier-only FW and curvature-corrected EK predictions. (b)~Log-odds scaling against inverse noise $1/D$ for \texttt{authorities} (\texttt{administration}/\texttt{leaders} and frozen cluster) and \texttt{solve} (wide vs.\ narrow cluster; 97.5\% Bonferroni bars shown at outer levels). (c)~Conditional spectrum $\Delta\mathrm{KL}(\text{EK}-\text{FW})$ and paired Fine/Coarse residence consistency; negative values favor EK. Full 8-cell ledger, \texttt{OTHER} mass, and censoring details appear in Appendix~\ref{app:hp4_real_language}, Table~\ref{tab:hp4_a2_sde_formal}.}
\label{fig:hp4_24d_dynamics_compact}
\end{figure}

\paragraph{Certified real-corpus geometry and fresh-seed SDEs.}
We extract RoBERTa-base (layers 9--11) token clouds across the disjoint WikiText-103 halves ($4{,}884$ reliable word kernels with $\ge 32$ occurrences per half), project to $d=24$ via PCA, and construct an unweighted ($\alpha=0$) mixture potential with shrunk covariances $\Sigma_k = \tau[(1-\lambda)C_k + \lambda\,\mathrm{tr}(C_k)I/d]$ ($\tau=1.2$, $\lambda=0.25$). Full-field optimization certifies 4,103 stable local minima, and all $10$ pre-designated core edges from our pilot hub screen (plus two added \texttt{solve} transitions to \texttt{describe}/\texttt{dismiss}) pass saddle and descent-branch certification across all $4/4$ cross-half views. From three response-blind, geometrically selected hubs across pilot-calibrated noise ladders ($q=B_1/D \in \{3.0, 4.2, 5.4\}$ nominal), we collect 8,320 fresh-seed Euler--Maruyama releases ($6{,}656$ Fine at $h=0.0005$ plus $1{,}664$ common-random-number Coarse pairs at $h=0.001$) with zero non-finite states, Fine right-censoring peaking at $1.95\%$ ($20/1{,}024$), tight Fine/Coarse convergence (paired residence agreement within 0.95\%; 98.86\% trajectory-wise exit match), and independent CPU/FP64 verification of all $8{,}236$ exited endpoints (Appendix~\ref{app:hp4_real_language}, Table~\ref{tab:hp4_a2_sde_formal}).

\paragraph{Direct SDE confirmation of entropy--enthalpy competition.}
Averaged equally across noise levels within each hub, incorporating saddle curvature consistently improves conditional exit distributions over barrier-only FW across all three hubs (Figure~\ref{fig:hp4_24d_dynamics_compact}). On \texttt{authorities} ($14$ certified direct exits, or \emph{outlets}), direct trajectories deliver a decisive, cross-noise reversal of the barrier ranking: curvature-favored \texttt{administration} dominates empirically at every noise level (31.98\%, 31.19\%, 29.54\%), far surpassing lowest-barrier FW leader \texttt{leaders} ($6.18\%, 8.48\%, 6.62\%$) and slashing conditional distributional error by $\Delta\mathrm{KL}(\text{EK}-\text{FW}) = -0.4848$ (95\% CI $[-0.5358, -0.4350]$). Both main-pair (\texttt{administration}/\texttt{leaders}: $+1.633, +1.296, +1.487$) and frozen-cluster ($+1.348, +1.196, +1.249$) log-odds remain strictly positive across all three levels where FW predicts strictly negative values, with an empirical intercept of $+1.680$ ($[0.876, 2.524]$ vs.\ FW $0$). On \texttt{solve} ($15$ outlets), pre-registered wide-vs.-narrow cluster log-odds shift monotonically with inverse noise ($+0.200 \to -0.381 \to -1.051$), confirming both the predicted negative weighted least-squares (WLS) slope ($-1.798$, $[-2.506, -1.121]$) and a positive super-FW intercept ($+1.317$, $[+0.518, +2.153]$), alongside conditional $\Delta\mathrm{KL} = -0.1645$ ($[-0.2501, -0.0813]$). On \texttt{think} ($11$ outlets, $2$ levels), EK lowers total variation distance to $0.1155$ and $0.0575$ and improves Fine $\Delta\mathrm{KL}$ to $-0.0465$ ($[-0.0763, -0.0162]$).

\paragraph{Pre-registered confirmation gates and non-asymptotic regime.}
Across our strict 8-gate pre-registered confirmation suite, 6/8 gates pass, confirming all four numerical-integrity gates, the persistent directional reversal on \texttt{authorities}, and inverse-noise scaling on \texttt{solve}. Two high-resolution asymptotic endpoint checks---the highest-noise Bonferroni interval on \texttt{solve} ($[-0.1343, +0.5434]$) and the lower-noise \texttt{know}/\texttt{guess} Wilson interval on \texttt{think} ($[0.8436, 1.3106]$, below both nominal EK $1.3628$ and FW $1.5067$)---leave the strict all-eight-gate criterion unmet. Taken together with explicitly accounted off-spectrum exits (\texttt{OTHER}: $25.88\%$--$35.06\%$ of \texttt{authorities} releases; $35.56\%$--$61.61\%$ of \texttt{solve} exits; full clock and sensitivity audit in Appendix~\ref{app:hp4_sde}), these diagnostics delineate the regime of \emph{finite-noise attenuation relative to nominal EK predictions}: even where high-dimensional anharmonicity and off-spectrum leakage attenuate exact asymptotic clocks, curvature-driven directional choice reversals remain robust.

\subsection{300D Co-occurrence Landscape: Anisotropic Barriers and Human Holdout}
\label{sec:real_300d_human}

\begin{table}[t]
\centering
\caption{\textbf{Exact barrier-difference ablations across certified directed edges in the full 300D Woodbury potential.} Entries report median absolute source-barrier shifts $|\Delta B|$ in nats (full distributions and scatter bridge in Appendix~\ref{app:hp4_bridge}, Figure~\ref{fig:hp4_300d_geometry_bridge}).}
\label{tab:hp4_geometry_summary}
\small
\begin{tabular}{lrr}
\toprule
Ablation Comparison (Source Barrier $|\Delta B|$) & Edges & Median [IQR] (nats) \\
\midrule
Anisotropic vs.\ isotropic 2-kernel & 477 & \textbf{0.453} [0.280, 0.693] \\
Full weighted ($\pi_w \propto f_w^{0.5}$) vs.\ unweighted & 467 & \textbf{0.239} [0.113, 0.426] \\
Full weighted vs.\ anisotropic weighted 2-kernel & 477 & \textbf{0.015} [0.007, 0.030] \\
\bottomrule
\end{tabular}
\end{table}

\paragraph{Anisotropy-dominated barriers in 300D.}
Having established curvature-driven exit reversals via direct SDEs in 24D, we next test whether the same anisotropic mixture construction scales to a 300D lexical space and generalizes to human free association. In $\mathbb{R}^{300}$, we anchor $4{,}884$ kernels at unit FastText300 vectors ($4{,}881$ passing two-half reliability; $3$ frozen fallback) and estimate $\pm 5$ SIF/inverse-distance co-occurrence covariances $\Sigma_k = \sigma_0^2 I + Q_k\,\mathrm{diag}(s_k)\,Q_k^\top$ ($24$ shape axes plus a shared isotropic floor), evaluated exactly via Woodbury and determinant identities. Split-half geometry is strongly reproducible: identical words achieve median leading-axis $|\cos| = 0.887$ versus $0.247$ across $8{,}192$ unrelated pairs (top-$24$ Grassmann overlap $0.558$ vs.\ $0.368$). Across $60 \times 12$ candidates in the frequency-weighted field ($\pi_w \propto f_w^{0.5}$, SUBTLEX-US), we certify 477/720 directed edges (independent full-kernel verification max Hessian-eigenvalue discrepancy $1.20\times 10^{-11}$). Table~\ref{tab:hp4_geometry_summary} establishes a clean geometric hierarchy: local anisotropy shifts source barriers by a median 0.453~nats and frequency weighting by 0.239~nats---reversing relative barrier ordering on 326/1,979 (16.47\%) same-source outlet pairs---whereas all remaining $4{,}882$ mixture components contribute only $0.015$~nats (3.35\% of anisotropy), yielding Pearson $r = 0.9995$ (Spearman $0.9996$) between two-kernel and full-field barriers on certified direct connections (Appendix~\ref{app:hp4_bridge}, Figure~\ref{fig:hp4_300d_geometry_bridge}). Because local anisotropic covariance thus dominates the direct landscape structure in $\mathbb{R}^{300}$, we next evaluate whether the component-level density score implied by Section~\ref{sec:potential_learning} predicts human associative choices without tuning.

\begin{figure}[t]
\centering
\includegraphics[width=\linewidth]{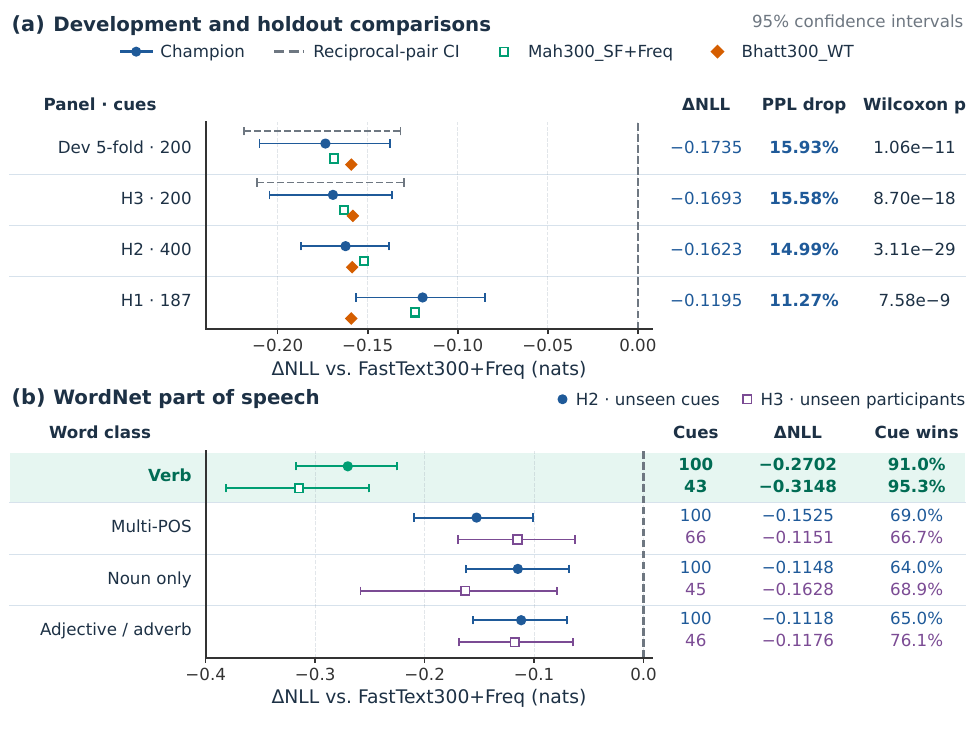}
\caption{\textbf{Zero-tuning one-shot holdout confirmation on human free association (SWOW-EN18~\citep{dedeyne2019}) in the 300D Woodbury landscape.} (a)~Conditional $\Delta\mathrm{NLL}$ relative to the matched-information \texttt{FastText300+Freq} baseline across 5-fold development CV and three frozen holdout panels (H3, H2, H1), with perplexity reductions and Wilcoxon $p$-values. (b)~WordNet part-of-speech breakdown across H2 and H3 highlighting concentrated gains on verbs ($91.0\%$ and $95.3\%$ cue-level win rates). Full model comparisons, coverage denominators, and secondary diagnostics appear in Appendix~\ref{app:hp4_real_language}, Tables~\ref{tab:hp4_b4_human_holdout}--\ref{tab:hp4_b4_pos_breakdown}.}
\label{fig:hp4_300d_holdout_compact}
\end{figure}

\paragraph{Zero-tuning human free-association holdout.}
Fitting and freezing all scoring weights strictly on $200$ development cues, we execute a single, dual-lock one-shot evaluation on the pre-reserved SWOW-EN18 test roster~\citep{dedeyne2019} (55,863 participants; $787$ cues; $52{,}383$ authorized records yielding 51,797 valid first responses (R1), of which 31,860 are scorable over the shared $3{,}797$-word candidate pool, $57.25\%$--$63.29\%$ coverage). Augmenting the matched \texttt{FastText300+Freq} feature set solely with the density-implied Mahalanobis quadratic and log-determinant volume terms (Section~\ref{sec:potential_learning}; exact frozen weights for both models in Appendix~\ref{app:hp4_holdout}), our frozen Champion formally confirms every primary criterion ( Figure~\ref{fig:hp4_300d_holdout_compact}). Conditional NLL and perplexity drop consistently across all three holdout panels: on H1 ($187$ unseen cues and participants, $57.25\%$ coverage), $\Delta\mathrm{NLL} = -0.1195$ ($[-0.1566, -0.0847]$, $p=7.58\times 10^{-9}$), reducing conditional perplexity by 11.27\%; on H2 ($400$ POS-balanced unseen cues and participants, $62.65\%$ coverage), $\Delta\mathrm{NLL} = -0.1623$ ($[-0.1870, -0.1380]$, $p=3.11\times 10^{-29}$), reducing perplexity by 14.99\%; and on H3 ($200$ development cues, unseen participants, $63.29\%$ coverage), $\Delta\mathrm{NLL} = -0.1693$ ($[-0.2046, -0.1366]$, reciprocal-pair clustered $[-0.2115, -0.1300]$, $p=8.70\times 10^{-18}$), reducing perplexity by 15.58\%. Stratifying by WordNet part of speech uncovers a striking concentration on verbs, reaching $\Delta\mathrm{NLL} = -0.2702$ ($[-0.3175, -0.2255]$, $p=5.02\times 10^{-16}$) with a 91.00\% cue-level win rate across $100$ unseen H2 verb cues, and $-0.3148$ with a 95.35\% win rate across $43$ participant-held-out H3 verb cues (H1 contains zero verb-only cues).

\paragraph{Robustness across formulations and single-step localization.}
These behavioral gains reflect genuine anisotropic geometry rather than a particular parameterization: improvements persist without the standalone cosine term (\texttt{Mah300\_SF+Freq}: $\Delta\mathrm{NLL} = -0.1236, -0.1520, -0.1631$), with \texttt{LogDet} alone on H2 ($-0.0144$, $p=1.10\times 10^{-4}$), and under an alternative frozen covariance formulation (\texttt{Bhatt300\_WT}: $-0.1592$ on H1). In ranking accuracy, the frozen Champion improves Top-10 accuracy across all three holdout panels ($47.9\% \to 48.8\%$ on H1, $42.0\% \to 43.2\%$ on H2, $41.6\% \to 43.9\%$ on H3) and Top-1 accuracy on H2 ($16.5\% \to 17.5\%$) and H3 ($15.7\% \to 16.9\%$), alongside a slight $-1.02$~pp Top-1 shift on H1 (Appendix~\ref{app:hp4_holdout}, Tables~\ref{tab:hp4_b4_human_holdout}--\ref{tab:hp4_b4_pos_breakdown}). Finally, on an exploratory common certified-saddle subset of $30/60$ development cues ($347/2{,}029$ valid R1, below the prespecified $40$-cue threshold), adding explicit 300D FW or constrained-EK saddle terms atop frozen covariance scoring shows no detectable incremental gain ($+0.0045$~nats; unconstrained $-0.0219$, CI spanning zero; Appendix~\ref{app:hp4_bridge})---consistent with the single-step marginal identifiability boundary analyzed in Section~\ref{sec:discussion}.

\section{Discussion and Scope}
\label{sec:discussion}

Our decomposition highlights two distinct roles of curvature: in the equal-barrier landscape, the narrow saddle's stiff transverse curvature favors the reference tube \texttt{c00} via the OM divergence term, yet reduces that channel's weak-noise escape share via the EK prefactor, whereas overall channel use aggregates a path ensemble governed at equilibrium by reactive flux~\citep{e2006transition}. Because all three observables derive from reversible gradient diffusion, opposite conditional probabilities $P(b\mid a)$ and $P(a\mid b)$ may differ while forward and reverse cycle products agree; persistent stationary circulation or order effects require nonreversible or context-dependent extensions.

Our real-language validations (complemented by a 512D visual landscape in Appendix~\ref{app:real_representation_case}) yield two broader lessons. First, in non-quadratic semantic potentials, curvature-driven choice reversals and inverse-noise scaling persist robustly beyond strict weak-noise asymptotics even when finite-noise attenuation shifts nominal EK clocks. Second, because any positive single-step marginal $P(w\mid c)$ over a fixed candidate set can be represented by a static softmax score $\log p(w\mid c)$, one-shot first responses directly test local anisotropic density geometry---strongly confirmed across holdout panels and especially on verbs---whereas separating transition paths from static geometry calls for time-resolved trajectories, response times, or multi-step chains atop the same landscape calculus.

\section*{Reproducibility Statement}
Appendices~\ref{app:proofs}--\ref{app:s3} specify the proofs, controlled potentials, event definitions, numerical methods, sampling budgets, frozen inference protocols, and complete outcomes.
Appendix~\ref{app:real_representation_case} gives the image-derived high-dimensional instance, certified local geometry, and independent finite-window measurements.
Saved artifacts include seeds, per-trajectory events, PDE cells, path coefficients, environment manifests, and source-result hashes.
Appendix~\ref{app:hp4_real_language} documents the disjoint-corpus language landscapes, pre-registered 24D SDE verification gates, 300D one-shot human holdout protocol, and SHA256 audit references for all public aggregate artifacts(with full SHA256 checksums archived in the reproducibility package).

\begingroup
\setlength{\bibsep}{5pt plus 1pt minus 1pt}
\expandafter\def\expandafter\UrlBreaks\expandafter{\UrlBreaks
  \do\a\do\b\do\c\do\d\do\e\do\f\do\0\do\1\do\2\do\3\do\4\do\5\do\6\do\7\do\8\do\9}
\bibliographystyle{plainnat}
\bibliography{references}
\endgroup

\clearpage
\appendix
\section{Technical Details and Proofs}
\label{app:proofs}

\subsection{Proof of the Onsager--Machlup Characterization}
\label{app:om_derivation}

\begin{proof}[Proof of Theorem~\ref{thm:om_characterization}]
Write $\mu=-\nabla\Phi$. We invoke the fixed-initial Onsager--Machlup small-tube ratio theorem for the additive isotropic diffusion
\[
dX_t=\mu(X_t)\,dt+\sqrt{2D}\,dW_t.
\]
The classical result for smooth reference curves is given by \citet[Chapter~VI, Section~9]{ikeda1989}; the extension to Cameron--Martin reference paths used here is established in \citet{zeitouni1989,shepp1992}. In the globally bounded setting $\mu\in C_b^2(\mathbb R^d;\mathbb R^d)$, for any $\gamma,\eta\in H^1([0,T];\mathbb R^d)$ with $\gamma(0)=\eta(0)=a$, this theorem yields, for uniform tubes,
\begin{equation}
\lim_{\varepsilon\downarrow0}
\frac{\mathbb P_a(B_\varepsilon(\gamma))}
     {\mathbb P_a(B_\varepsilon(\eta))}
=\exp\{-S_{\mu,D}^{T}[\gamma]+S_{\mu,D}^{T}[\eta]\},
\label{eq:app_om_general_ratio}
\end{equation}
where
\begin{equation}
\begin{aligned}
S_{\mu,D}^{T}[\gamma]
=\int_0^T\left[
\frac{1}{4D}\|\dot\gamma(t)-\mu(\gamma(t))\|^2
\right.\left.{}+\frac12\nabla\!\cdot\mu(\gamma(t))
\right]dt .
\end{aligned}
\label{eq:app_om_general_action}
\end{equation}
This is the continuous-time state-path objective selected by shrinking tube probabilities~\citep{dutra2014}.

Assumption~\ref{ass:well_posedness} implies $\mu\in C^2(\mathbb R^d;\mathbb R^d)$, but it does not require $\mu$ or its first two derivatives to be globally bounded. This does not restrict the present tube comparison, because the small-tube events around two fixed reference paths are localized to a compact region. Indeed, the images of $\gamma$ and $\eta$ are compact. Choose $\varepsilon_0>0$ and a compact set $K$ whose interior contains their closed $\varepsilon_0$-neighborhoods. A smooth cutoff then produces $\widetilde\mu\in C_b^2(\mathbb R^d;\mathbb R^d)$ that agrees with $\mu$ on a neighborhood of $K$.

Couple the diffusions driven by $\mu$ and $\widetilde\mu$ using the same Brownian motion and the same initial condition. Pathwise uniqueness implies that the coupled processes agree until they leave the region on which the two drifts coincide. For every $0<\varepsilon<\varepsilon_0$, each of the tube events $B_\varepsilon(\gamma)$ and $B_\varepsilon(\eta)$ remains inside this region. Hence the corresponding tube-event indicators, and therefore their probabilities, are identical for the two diffusions. Applying the cited $C_b^2$ small-tube ratio theorem to $\widetilde\mu$ proves Eq.~(\ref{eq:app_om_general_ratio}) for the original diffusion, while the two action functionals coincide along $\gamma$ and $\eta$.

For $\mu=-\nabla\Phi$,
\[
\nabla\!\cdot\mu=-\Delta\Phi,
\qquad
\dot\gamma-\mu(\gamma)=\dot\gamma+\nabla\Phi(\gamma).
\]
Thus Eq.~(\ref{eq:app_om_general_action}) is exactly
$S_{\mathrm{OM},D}^{T}$ in Eq.~(\ref{eq:om_action}), and
Eq.~(\ref{eq:app_om_general_ratio}) proves
Eq.~(\ref{eq:om_tube_ratio}).

Finally, if
\[
\gamma_{\mathrm{OM}}^*
\in
\arg\min_{\gamma\in\Gamma_{a,b}^{T}}
S_{\mathrm{OM},D}^{T}[\gamma],
\]
then for any admissible $\eta$,
\[
-S_{\mathrm{OM},D}^{T}[\gamma_{\mathrm{OM}}^*]
+
S_{\mathrm{OM},D}^{T}[\eta]
\ge0.
\]
Therefore
\[
\lim_{\varepsilon\downarrow0}
\frac{
\mathbb P_a(B_\varepsilon(\gamma_{\mathrm{OM}}^*))
}{
\mathbb P_a(B_\varepsilon(\eta))
}
\ge1,
\]
so every action minimizer is a most-probable reference path in the
small-tube sense.
\end{proof}

\paragraph{Independent coefficient check via Girsanov.}
Although the theorem above already proves the required OM formula, it is
useful to independently verify the coefficient and sign of the
divergence term.

Under the stronger bounded-drift condition above, Novikov's condition
holds on every finite time interval. Girsanov's theorem gives, relative
to the zero-drift process with the same diffusion coefficient,
\[
\begin{aligned}
\frac{dP^{\mu}}{dP^{W}}
=
\exp\left[
\frac{1}{2D}
\int_0^T
\mu(X_t)\cdot dX_t^{\mathrm{It\hat{o}}}
\right.\left.{}-
\frac{1}{4D}
\int_0^T
\|\mu(X_t)\|^2dt
\right].
\end{aligned}
\]

For constant diffusion, the It\^o--Stratonovich conversion follows from
quadratic covariation:
\[
\begin{aligned}
\int_0^T
\mu(X_t)\circ dX_t
=
\int_0^T
\mu(X_t)\cdot dX_t^{\mathrm{It\hat{o}}}
{}+
\frac12
\sum_{i=1}^d
[\mu_i(X),X_i]_T.
\end{aligned}
\]
Since
\[
d[X_i,X_j]_t
=
2D\,\delta_{ij}\,dt,
\]
we have
\[
\sum_{i=1}^d
[\mu_i(X),X_i]_T
=
2D
\int_0^T
\nabla\!\cdot\mu(X_t)\,dt.
\]
Consequently,
\begin{equation}
\label{eq:ito_strat_conversion}
\int_0^T
\mu(X_t)\cdot dX_t^{\mathrm{It\hat{o}}}
=
\int_0^T
\mu(X_t)\circ dX_t
-
D
\int_0^T
\nabla\!\cdot\mu(X_t)\,dt.
\end{equation}

For $\mu=-\nabla\Phi$, the Stratonovich chain rule gives
\[
\int_0^T
\mu(X_t)\circ dX_t
=
-\bigl(\Phi(X_T)-\Phi(X_0)\bigr),
\]
while
\[
\nabla\!\cdot\mu=-\Delta\Phi.
\]
Substitution into the Girsanov exponent gives
\[
\begin{aligned}
-\frac{\Phi(X_T)-\Phi(X_0)}{2D}
+
\frac12
\int_0^T\Delta\Phi(X_t)\,dt
{}-
\frac{1}{4D}
\int_0^T
\|\nabla\Phi(X_t)\|^2dt.
\end{aligned}
\]
Combining this with the zero-drift Cameron--Martin contribution
\[
-\frac{1}{4D}
\int_0^T
\|\dot\gamma(t)\|^2dt
\]
and using
\[
\Phi(\gamma(T))-\Phi(\gamma(0))
=
\int_0^T
\dot\gamma(t)\cdot\nabla\Phi(\gamma(t))\,dt
\]
gives
\[
\begin{aligned}
-\frac{1}{4D}
\int_0^T
\|\dot\gamma+\nabla\Phi(\gamma)\|^2dt
{}+
\frac12
\int_0^T
\Delta\Phi(\gamma)\,dt
=
-S_{\mathrm{OM},D}^{T}[\gamma].
\end{aligned}
\]
This independently confirms both the coefficient $1/2$ and the negative sign of the Laplacian term in the action.

\subsection{Relation to the Fixed-Endpoint Action of Raja et al.}
\label{app:raja_comparison}

To compare Eq.~(\ref{eq:om_action}) directly with
\citet{raja2025}, consider the drift
\[
\mu(x)
=
-\frac{1}{\zeta}\nabla\phi(x).
\]
The OM action becomes
\[
\begin{aligned}
S_{\mathrm{OM},D}^{T}[\gamma]
=
\frac{1}{4D}
\int_0^T
\left\|
\dot\gamma
+
\frac{1}{\zeta}\nabla\phi(\gamma)
\right\|^2dt
{}-
\frac{1}{2\zeta}
\int_0^T
\Delta\phi(\gamma)\,dt.
\end{aligned}
\]
Expanding the square and using
\[
\int_0^T
\dot\gamma(t)\cdot\nabla\phi(\gamma(t))\,dt
=
\phi(b)-\phi(a)
\]
gives
\[
\begin{aligned}
S_{\mathrm{OM},D}^{T}[\gamma]
=
\frac{1}{4D}
\int_0^T
\left[
\|\dot\gamma\|^2
+
\frac{1}{\zeta^2}\|\nabla\phi(\gamma)\|^2
\right.\left.{}-
\frac{2D}{\zeta}\Delta\phi(\gamma)
\right]dt 
+
\frac{\phi(b)-\phi(a)}{2D\zeta}.
\end{aligned}
\]
The integral term is exactly the fixed-endpoint form used in
Appendix~D of \citet{raja2025}. The remaining term depends only on the
endpoints $a$ and $b$. Hence, for fixed endpoints and fixed $T$, the two
forms differ only by an additive constant and therefore have identical
path minimizers.

\subsection{Discretization and the Minimum-Energy Functional}
\label{app:discretization}

There is an important distinction between discretizing the
Onsager--Machlup functional and maximizing the joint transition density
of an Euler--Maruyama discretization.

The Euler--Maruyama scheme for Eq.~(\ref{eq:sde}) is
\[
\begin{gathered}
X_{k+1}
=
X_k
-
\nabla\Phi(X_k)\Delta t
+
\sqrt{2D\Delta t}\,\xi_k,
\\
\xi_k\sim\mathcal N(0,I_d).
\end{gathered}
\]
Multiplying its Gaussian transition densities yields the discrete
objective
\[
S_{\mathrm{E}}^{(L)}
=
\sum_{k=0}^{L-1}
\frac{\Delta t}{4D}
\left\|
\frac{x_{k+1}-x_k}{\Delta t}
+
\nabla\Phi(x_k)
\right\|^2.
\]
This is the discrete analogue of the minimum-energy functional and does not contain the drift-divergence correction.

It should not, in general, be identified with the continuous-time Onsager--Machlup path objective~\citep{dutra2014}.
In particular, when $\nabla\!\cdot\mu$ depends on the state, the minimum-energy and Onsager--Machlup functionals may have different minimizers. 
For fixed $T$, they are guaranteed to have the same path minimizers whenever the integrated divergence correction is path-independent; a simple sufficient case is a state-independent drift divergence.

For the full OM objective, we instead discretize
Eq.~(\ref{eq:om_action}) itself. A midpoint approximation is
\[
\begin{aligned}
S_{\mathrm{OM}}^{(L)}
=
\sum_{k=0}^{L-1}
\Delta t
\left[
\frac{1}{4D} \left\| \frac{x_{k+1}-x_k}{\Delta t} + \nabla\Phi(\bar x_k) \right\|^2\right.\left.{}- \frac12\Delta\Phi(\bar x_k)
\right],
\end{aligned}
\]
where
\[
\bar x_k=\frac{x_k+x_{k+1}}{2}.
\]
The Euler minimum-energy objective and the full OM objective are therefore
treated as distinct path objectives in our experiments rather than as
two equivalent discretization conventions.

\subsection{Freidlin--Wentzell Scaling and Transition-Cost Properties}
\label{app:fw_properties}

\paragraph{Why the full OM action is not a free-time cost.}
Let $m$ be a non-degenerate local minimum of $\Phi$. Then
\[
\nabla\Phi(m)=0,
\qquad
\nabla^2\Phi(m)\succ0,
\qquad
\Delta\Phi(m)>0.
\]
Fix arbitrary endpoints $a,b\in\mathbb R^d$. Choose any
$H^1$ path $\gamma_1$ from $a$ to $m$ with duration $T_1$ and any
$H^1$ path $\gamma_2$ from $m$ to $b$ with duration $T_2$. Since these
paths have compact images and $\Phi\in C^2$, both have finite OM action.

For any $\tau>0$, insert between them the constant path
\[
\gamma_m(t)\equiv m,
\qquad
t\in[0,\tau].
\]
By additivity of the action under concatenation,
\[
\begin{aligned}
S_{\mathrm{OM},D}^{T_1+\tau+T_2}
[\gamma_1*\gamma_m*\gamma_2] 
=
S_{\mathrm{OM},D}^{T_1}[\gamma_1]
+
S_{\mathrm{OM},D}^{\tau}[\gamma_m]
+
S_{\mathrm{OM},D}^{T_2}[\gamma_2].
\end{aligned}
\]
At the minimum $m$,
\[
S_{\mathrm{OM},D}^{\tau}[\gamma_m]
=
-\frac{\tau}{2}\Delta\Phi(m).
\]
Hence
\[
S_{\mathrm{OM},D}^{T_1+\tau+T_2}
[\gamma_1*\gamma_m*\gamma_2]
=
C-\frac{\tau}{2}\Delta\Phi(m),
\]
where $C$ is independent of $\tau$. Since $\Delta\Phi(m)>0$,
\[
S_{\mathrm{OM},D}^{T_1+\tau+T_2}
[\gamma_1*\gamma_m*\gamma_2]
\longrightarrow-\infty
\qquad
\text{as }\tau\to\infty.
\]
Therefore the unrestricted free-time infimum of the full OM action is
$-\infty$ whenever such a stable minimum is available. This justifies
restricting the full OM functional to fixed time horizons.

\paragraph{Freidlin--Wentzell scaling.}
Set
\[
\varepsilon=2D.
\]
Then Eq.~(\ref{eq:sde}) takes the standard small-noise form
\[
dX_t
=
-\nabla\Phi(X_t)\,dt
+
\sqrt{\varepsilon}\,dW_t.
\]
The Freidlin--Wentzell path-space large-deviation principle has speed
$\varepsilon^{-1}=(2D)^{-1}$ and rate functional
\[
I_T[\gamma]
=
\frac12
\int_0^T
\|\dot\gamma(t)+\nabla\Phi(\gamma(t))\|^2dt
\]
for absolutely continuous paths with square-integrable derivative.
Thus the logarithmic probability of a path neighborhood is governed by
\[
\exp\left(
-\frac{I_T[\gamma]}{2D}
\right)
\]
at leading weak-noise order, and minimizing $I_T$ over both paths and
durations yields the quasipotential in
Eq.~(\ref{eq:quasipotential})~\citep{freidlin1998}.

\begin{proof}[Proof of Proposition~\ref{prop:fw_cost_properties}]
We prove the claims in order.

\paragraph{(i) Nonnegativity and $V(a,a)=0$.}
For every admissible path,
\[
I_T[\gamma]
=
\frac12
\int_0^T
\|\dot\gamma+\nabla\Phi(\gamma)\|^2dt
\ge0.
\]
Taking infima preserves nonnegativity, hence
\[
V(a,b)\ge0.
\]

To show $V(a,a)=0$, consider the constant path
$\gamma_T(t)\equiv a$ on $[0,T]$. Its action is
\[
I_T[\gamma_T]
=
\frac{T}{2}
\|\nabla\Phi(a)\|^2.
\]
Therefore
\[
0
\le
V(a,a)
\le
\frac{T}{2}
\|\nabla\Phi(a)\|^2
\]
for every $T>0$. Letting $T\downarrow0$ gives
\[
V(a,a)=0.
\]

\paragraph{(ii) Triangle inequality.}
Let $\epsilon>0$. By the definition of the infimum, there exist
durations $T_1,T_2>0$ and admissible paths
$\gamma_1\in\Gamma_{a,b}^{T_1}$ and
$\gamma_2\in\Gamma_{b,c}^{T_2}$ such that
\[
I_{T_1}[\gamma_1]
\le
V(a,b)+\epsilon,
\]
and
\[
I_{T_2}[\gamma_2]
\le
V(b,c)+\epsilon.
\]
Their concatenation
\[
\gamma_1*\gamma_2
\in
\Gamma_{a,c}^{T_1+T_2}
\]
is absolutely continuous. Since the action is an integral over time,
\[
I_{T_1+T_2}[\gamma_1*\gamma_2]
=
I_{T_1}[\gamma_1]
+
I_{T_2}[\gamma_2].
\]
Hence
\[
V(a,c)
\le
V(a,b)+V(b,c)+2\epsilon.
\]
Since $\epsilon>0$ is arbitrary,
\[
V(a,c)
\le
V(a,b)+V(b,c).
\]

\paragraph{(iii) Zero cost along deterministic relaxation.}
Suppose the deterministic trajectory $\varphi$ initialized at $a$ satisfies
\[
\begin{gathered}
\dot\varphi(t)
=
-\nabla\Phi(\varphi(t)),
\qquad
\varphi(0)=a,
\\
\varphi(t)\to b
\quad\text{as }t\to\infty.
\end{gathered}
\]
Continuity of the vector field implies that $b$ is an equilibrium, so
\[
\nabla\Phi(b)=0.
\]

For any $T>0$, following $\varphi$ on $[0,T]$ incurs zero action:
\[
I_T[\varphi]
=
0.
\]
Let
\[
y_T:=\varphi(T).
\]
Connect $y_T$ to $b$ over one unit of time by
\[
\eta_T(s)
=
(1-s)y_T+sb,
\qquad s\in[0,1].
\]
Since $\nabla\Phi$ is locally Lipschitz near $b$ and
$\nabla\Phi(b)=0$, there exists $L>0$ such that, for all sufficiently
large $T$,
\[
\|\nabla\Phi(\eta_T(s))\|
\le
L\|y_T-b\|.
\]
Also,
\[
\|\dot\eta_T(s)\|
=
\|b-y_T\|.
\]
Therefore
\[
\begin{aligned}
I_1[\eta_T]
&=
\frac12
\int_0^1
\|\dot\eta_T+\nabla\Phi(\eta_T)\|^2ds \\
&\le
\frac12(1+L)^2\|y_T-b\|^2.
\end{aligned}
\]
Because $y_T\to b$,
\[
I_1[\eta_T]\to0.
\]
Concatenating $\varphi|_{[0,T]}$ with $\eta_T$ gives
\[
0
\le
V(a,b)
\le
I_1[\eta_T]
\longrightarrow0,
\]
and hence
\[
V(a,b)=0.
\]

\end{proof}

\begin{proof}[Proof of Proposition~\ref{prop:direct_exit_cost}]
For any absolutely continuous path $\gamma$, expanding the square in
the FW action gives
\begin{equation}
\label{eq:fw_gradient_identity}
\begin{aligned}
I_T[\gamma]
&=
\frac12\int_0^T
\|\dot\gamma-\nabla\Phi(\gamma)\|^2\,dt
{}+
2\int_0^T
\dot\gamma\cdot\nabla\Phi(\gamma)\,dt\\
&=
\frac12\int_0^T
\|\dot\gamma-\nabla\Phi(\gamma)\|^2\,dt
{}+
2\bigl(\Phi(\gamma(T))-\Phi(\gamma(0))\bigr).
\end{aligned}
\end{equation}
Every path admissible in Eq.~(\ref{eq:direct_exit_cost}) starts at $a$
and ends on $\Sigma_{ab}$. Since $s_{ab}$ minimizes $\Phi$ on that
channel, Eq.~(\ref{eq:fw_gradient_identity}) implies
\[
I_T[\gamma]
\ge
2\bigl(\Phi(\gamma(T))-\Phi(a)\bigr)
\ge
2\bigl(\Phi(s_{ab})-\Phi(a)\bigr).
\]
Taking the infimum yields the lower bound on
$V_{\mathrm{dir}}(a,b)$.

For the matching upper bound, reverse the descending branch from
$s_{ab}$ to $a$. Along this uphill branch,
$\dot\gamma=\nabla\Phi(\gamma)$, so
Eq.~(\ref{eq:fw_gradient_identity}) gives action equal to twice the
increase in potential. Truncate the branch near its equilibrium
endpoints and join it to $a$ and $s_{ab}$ with short segments that
remain in $\mathcal B_a$ before the terminal time. Local regularity and
the vanishing drift at both endpoints make the connectors' actions tend
to zero. These admissible paths therefore have actions tending to
$2(\Phi(s_{ab})-\Phi(a))$. Combining the bounds proves the first
identity in Eq.~(\ref{eq:gradient_barrier}). Applying the same argument
to $\Sigma_{ba}$ proves the reverse identity.
\end{proof}

\subsection{Association Probabilities from Metastable Exit Rates}
\label{app:association_probability}

We now state the metastable conditions used in Section~\ref{sec:association_probability}.  Consider the overdamped gradient diffusion
\[
dX_t
=
-\nabla\Phi(X_t)\,dt
+
\sqrt{2D}\,dW_t,
\]
and fix a source minimum $a$.  On the relevant sublevel set, assume that $\Phi$ is confining and Morse, the basin of $a$ contains no additional minimum at the escape scale, and every direct boundary channel from $a$ to a competitor $b\in\mathcal C(a)$ passes through one of finitely many isolated index-one saddles in a set $\mathcal S_{ab}$.  We further assume the metastable separation under which intrabasin relaxation is asymptotically faster than interbasin escape.  These conditions make the reduced competing-rate description well defined.

Let $H_a=\nabla^2\Phi(a)$, $H_s=\nabla^2\Phi(s)$, and let $\lambda_-(s)<0$ be the unique negative eigenvalue of $H_s$. For the first exit from the source basin, the Eyring--Kramers expansion for the aggregate rate through channels toward $b$ is
\begin{equation}
\begin{aligned}
k_D(a,b) =\sum_{s\in\mathcal S_{ab}}
\frac{|\lambda_-(s)|}{\pi}
\sqrt{\frac{\det H_a}{|\det H_s|}}
 \exp\!\left[-\frac{\Phi(s)-\Phi(a)}{D}\right]
\bigl(1+o(1)\bigr).
\end{aligned}
\label{eq:app_ek_explicit}
\end{equation}
Define the lowest barrier among the direct channels to $b$ by
\[
\Delta\Phi_{ab}
:=
\min_{s\in\mathcal S_{ab}}
\bigl[\Phi(s)-\Phi(a)\bigr].
\]
The direct-exit barrier identity gives $V_{\mathrm{dir}}(a,b)=2\Delta\Phi_{ab}$. Factoring this scale from Eq.~(\ref{eq:app_ek_explicit}) yields
\[
\begin{gathered}
k_D(a,b)
=
\kappa_{ab}(D)
\exp\left(
-\frac{V_{\mathrm{dir}}(a,b)}{2D}
\right),
\\
\lim_{D\to0}2D\log\kappa_{ab}(D)=0.
\end{gathered}
\]
The curvature factors of saddles attaining the lowest barrier add in $\kappa_{ab}$; higher-barrier channels contribute exponentially smaller terms. This establishes Eq.~(\ref{eq:metastable_rate}) for the aggregate direct rate to $b$ \citep{bovier2004,lelievre2025}.

\begin{proof}[Proof of Proposition~\ref{prop:association_probability}]
Substituting Eq.~(\ref{eq:metastable_rate}) into Eq.~(\ref{eq:association_from_rates}) gives Eq.~(\ref{eq:association_rate_form}). Set $V_*:=V_{\min}^{\mathrm{dir}}(a)$ and factor $\exp[-V_*/(2D)]$ from its denominator. Then
\[
\begin{aligned}
-2D\log P_D^{\mathrm{assoc}}(b\mid a)
&=
V_{\mathrm{dir}}(a,b)-V_*
-2D\log\kappa_{ab}(D)\\
&{}+
2D\log\!\left[
\sum_{c\in\mathcal C(a)}
\kappa_{ac}(D)
\exp\!\left(
-\frac{V_{\mathrm{dir}}(a,c)-V_*}{2D}
\right)
\right].
\end{aligned}
\]
Choose $c_*\in\mathcal C(a)$ with $V_{\mathrm{dir}}(a,c_*)=V_*$. The sum inside the logarithm is bounded below by $\kappa_{ac_*}(D)$ and above by $\sum_{c\in\mathcal C(a)}\kappa_{ac}(D)$. Finiteness of $\mathcal C(a)$ and subexponentiality of its prefactors imply that $2D$ times the logarithm of both bounds tends to zero. The prefactor term for $b$ also vanishes on this scale, proving Eq.~(\ref{eq:association_ldp}).
\end{proof}

If a unique $b_*\in\mathcal C(a)$ has the smallest direct-exit cost, then $P_D^{\mathrm{assoc}}(b_*\mid a)\to1$ as $D\to0$. When several exits share the minimum cost, their probabilities agree at exponential order and their relative limiting weights, when they exist, are determined by the corresponding prefactors.

\subsection{Potential Learning and Association Attractors}
\label{app:potential_learning}

\begin{proof}[Proof of Proposition~\ref{prop:density_potential}]
Let
\[
\pi_D(z)=Z_D^{-1}\exp[-\Phi(z)/D]
\]
be normalizable.  The generator admits the divergence-form identity
\begin{equation}
\mathcal L_D f
=-\nabla\Phi\cdot\nabla f+D\Delta f
=D\,\pi_D^{-1}\nabla\!\cdot(\pi_D\nabla f).
\label{eq:app_generator_divergence_form}
\end{equation}
For $f,g\in C_c^\infty(\mathbb R^d)$, integration by parts gives
\begin{equation}
\begin{aligned}
\int f\,\mathcal L_D g\,\pi_D\,dz
&=-D\int \nabla f\cdot\nabla g\,\pi_D\,dz
\\&=\int g\,\mathcal L_D f\,\pi_D\,dz .
\end{aligned}
\label{eq:app_generator_symmetry}
\end{equation}
Thus the generator is symmetric in $L^2(\pi_D)$.  Together with the
nonexplosion assumption, which makes the Markov semigroup conservative,
Eq.~(\ref{eq:app_generator_symmetry}) establishes invariance and
reversibility of $\pi_D$.

Now set $\Phi=\Phi_p=-D_0\log p+C$.  Direct differentiation yields
\[
-\nabla\Phi_p=D_0\nabla\log p,
\]
which proves the drift identity in Proposition~\ref{prop:density_potential}.  At $D=D_0$,
\[
Z_{D_0}^{-1}\exp[-\Phi_p(z)/D_0]
=Z_{D_0}^{-1}e^{-C/D_0}p(z)=p(z),
\]
because $p$ is normalized.  More generally,
\[
\exp[-\Phi_p(z)/D]=e^{-C/D}p(z)^{D_0/D}.
\]
Whenever $Z_p(D)<\infty$, normalization gives the invariant-density formula in Proposition~\ref{prop:density_potential}.

It remains to prove uniqueness.  Let $\widetilde\Phi$ generate a gradient
diffusion at scale $D_0$ that is reversible with strictly positive invariant
density $p$.  For a constant scalar diffusion coefficient, reversibility is
equivalent to vanishing stationary probability current.  Hence
\[
-p\nabla\widetilde\Phi-D_0\nabla p=0,
\qquad\text{so}\qquad
\nabla\widetilde\Phi=-D_0\nabla\log p.
\]
Since $\mathbb R^d$ is connected,
$\widetilde\Phi=-D_0\log p+C$.  This proves the correspondence and its
uniqueness up to an additive constant.
\end{proof}

\begin{proof}[Proof of Proposition~\ref{prop:modes_attractors}]
Since $p(z)>0$,
\[
\nabla\Phi_p(z)
=
-D_0\nabla\log p(z)
=
-\frac{D_0}{p(z)}\nabla p(z).
\]
Thus
\[
\nabla\Phi_p(m)=0
\quad\Longleftrightarrow\quad
\nabla p(m)=0.
\]
Hence $p$ and $\Phi_p$ have the same critical points.

At a critical point $m$, differentiating once more gives
\[
\nabla^2\Phi_p(m)
=
-D_0\nabla^2\log p(m).
\]
Using
\[
\nabla^2\log p
=
\frac{1}{p}\nabla^2p
-
\frac{1}{p^2}
\nabla p\,\nabla p^\top
\]
and $\nabla p(m)=0$, we obtain
\begin{equation}
\label{eq:hessian_density_potential}
\nabla^2\Phi_p(m)
=
-\frac{D_0}{p(m)}\nabla^2p(m).
\end{equation}
Because $D_0>0$ and $p(m)>0$,
\[
\nabla^2p(m)\prec0
\quad\Longleftrightarrow\quad
\nabla^2\Phi_p(m)\succ0.
\]
Therefore a non-degenerate local maximum of $p$ is exactly a
non-degenerate local minimum of $\Phi_p$, and conversely.

It remains to establish local dynamical stability. Let
\[
F(z):=-\nabla\Phi_p(z)
\]
be the deterministic vector field. At a potential minimum $m$,
\[
F(m)=0,
\]
and its Jacobian is
\[
DF(m)
=
-\nabla^2\Phi_p(m).
\]
Since
\[
\nabla^2\Phi_p(m)\succ0,
\]
all eigenvalues of $DF(m)$ are strictly negative. The linearization
criterion for autonomous ODEs therefore implies that $m$ is a locally
exponentially stable equilibrium of
\[
\dot z=-\nabla\Phi_p(z).
\]
This proves the result.
\end{proof}

\FloatBarrier
\subsection{Notation}
Table~\ref{tab:notation} collects the notation used in the proofs.

\begin{table}[H]
\centering
\caption{Notation used in the theoretical development.}
\label{tab:notation}
\begin{tabular}{ll}
\toprule
Symbol & Meaning \\
\midrule
$\mathcal Z=\mathbb R^d$ & Ambient representation space \\
$X_t$ & Stochastic association state \\
$\gamma(t)$ & Absolutely continuous reference path \\
$\Phi:\mathbb R^d\to\mathbb R$ & Cognitive potential \\
$\mu=-\nabla\Phi$ & Deterministic drift field \\
$D$ & Diffusion coefficient / noise strength \\
$D_0$ & Fixed density-calibration / potential scale \\
$S_{\mathrm{OM},D}^{T}[\gamma]$ & Fixed-time full OM action \\
$I_T[\gamma]$ & Freidlin--Wentzell rate action \\
$C_{\mathrm{OM},D}^{T}(a,b)$ & Optimal fixed-time OM cost \\
$\mathcal B_a$ & Deterministic basin of minimum $a$ \\
$\Sigma_{ab}$ & Direct boundary exit channel from $a$ toward $b$ \\
$V(a,b)$ & Unrestricted FW cost to endpoint $b$ \\
$V_{\mathrm{dir}}(a,b)$ & Basin-constrained direct-exit cost \\
$\mathcal M_p$ & Non-degenerate modes of the representation density \\
$\mathcal C(a)$ & Direct metastable competitors accessible from $a$ \\
$k_D(a,b)$ & Aggregate direct transition rate from $a$ to $b$ \\
$\kappa_{ab}(D)$ & Subexponential transition-rate prefactor \\
$P_D^{\mathrm{assoc}}(b\mid a)$ & Normalized next-state probability \\
\bottomrule
\end{tabular}
\end{table}

\FloatBarrier
\clearpage
\section{Barrier Scaling of Free-Time Escape Rates}
\label{app:s1}
\small
\makeatletter
\renewcommand\subsection{\@startsection{subsection}{2}{\z@}{-10pt plus 2pt minus 1pt}{4pt plus 1pt}{\normalfont\large\bfseries}}
\renewcommand\paragraph{\@startsection{paragraph}{4}{\z@}{6pt plus 1pt minus 1pt}{-0.6em}{\normalfont\bfseries}}
\makeatother
\setlength{\textfloatsep}{10pt plus 2pt minus 2pt}
\setlength{\intextsep}{9pt plus 2pt minus 2pt}
\setlength{\floatsep}{9pt plus 2pt minus 2pt}
\captionsetup{skip=5pt}
\setlength{\abovedisplayskip}{6pt plus 2pt minus 2pt}
\setlength{\belowdisplayskip}{6pt plus 2pt minus 2pt}
\setlength{\abovedisplayshortskip}{3pt plus 1pt}
\setlength{\belowdisplayshortskip}{4pt plus 1pt minus 1pt}

\subsection{M\"uller--Brown Landscape and Transition Geometry}
\label{app:s1_landscape}

The two exits in Section~\ref{sec:s1} reach the same central well $a_c$ from the deep and right minima $a_d$ and $a_r$. We use the dimensionless M\"uller--Brown potential
\begin{equation}
\Phi(x,y)=0.01\sum_{i=1}^{4}A_i
 \exp\!\left[u_i(x-x_i)^2+v_i(x-x_i)(y-y_i)+w_i(y-y_i)^2\right].
\label{eq:s1_mb_potential}
\end{equation}
\begin{center}
\small
\begin{tabular}{c|rrrrrr}
$i$ & $A_i$ & $u_i$ & $v_i$ & $w_i$ & $x_i$ & $y_i$ \\
\hline
1 & $-200$ & $-1$ & $0$ & $-10$ & $1$ & $0$ \\
2 & $-100$ & $-1$ & $0$ & $-10$ & $0$ & $0.5$ \\
3 & $-170$ & $-6.5$ & $11$ & $-6.5$ & $-0.5$ & $1.5$ \\
4 & $15$ & $0.7$ & $0.6$ & $0.7$ & $-1$ & $1$
\end{tabular}
\end{center}
The factor $0.01$ rescales energy while preserving the critical points. Newton refinement and Hessian classification resolve two index-one saddles, one for each exit (Table~\ref{tab:s1_critical}).

\begin{table}[!htbp]
\caption{\textbf{Critical points of the scaled M\"uller--Brown potential.} Hessian spectra distinguish the three minima from the two index-one saddles. The barriers are $\Delta\Phi_{dc}=1.060347$ and $\Delta\Phi_{rc}=0.359178$.}
\label{tab:s1_critical}
\centering
\small
\begin{tabular}{lrrrr}
\toprule
Point & $x$ & $y$ & $\Phi$ & $\operatorname{eig}(\nabla^2\Phi)$ \\
\midrule
$a_d$    & $-0.558224$ & $1.441726$ & $-1.466995$ & $(4.1053,40.6820)$ \\
$a_c$    & $-0.050011$ & $0.466694$ & $-0.807678$ & $(2.2104,14.7920)$ \\
$a_r$    & $ 0.623499$ & $0.028038$ & $-1.081667$ & $(5.4384,30.0540)$ \\
$s_{dc}$ & $-0.822002$ & $0.624313$ & $-0.406648$ & $(-7.5086,4.9024)$ \\
$s_{rc}$ & $ 0.212487$ & $0.292988$ & $-0.722489$ & $(-7.3525,5.1089)$ \\
\bottomrule
\end{tabular}
\end{table}

\subsection{Saddle Connections and Path Resolution}
\label{app:s1_mep}

From each saddle $s$, we follow $\dot z=-\nabla\Phi(z)$ from $s\pm10^{-5}e_-$ along the unstable unit eigenvector $e_-$ to within $10^{-7}$ of the two minima (DOP853, relative and absolute tolerances $10^{-10}$ and $10^{-12}$, maximum step $0.04$). Joining two 201-node arc-length grids at $s$ gives a 401-node path whose peak fixes the barrier. With centered unit tangents $\widehat t_j$, the maximum normal force satisfies
\begin{equation}
R_\perp=\max_j\|(I-\widehat t_j\widehat t_j^\top)\nabla\Phi(z_j)\|_2
<10^{-6}.
\end{equation}
The deep and right residuals are $1.5932\times10^{-7}$ and $6.6250\times10^{-9}$. Halving the initial displacement, maximum step and endpoint radius and tightening both tolerances tenfold moves the paths by at most $5.0786\times10^{-9}$ and $6.1298\times10^{-10}$ at matched normalized arc lengths (threshold $10^{-5}$).

\subsection{First Arrivals and Cause-Specific Rates}
\label{app:s1_sampling}

From each source minimum we integrate $dZ_t=-\nabla\Phi(Z_t)\,dt+\sqrt{2D}\,dW_t$ by Euler--Maruyama with $\Delta t=5\times10^{-4}$. The seven noise levels satisfy
\begin{equation}
D_j=\Delta\Phi/q_j,\qquad q_j\in\{3.9,4.6,5.3,6.0,6.7,7.4,8.1\}.
\end{equation}
First entry into the radius-$0.12$ core of $a_c$ counts as a target event. Entry into the other outer core is a competing event. Downhill relaxation from the saddle to the target core preserves the leading escape exponent. With $\lambda_+(s)$ the unstable drift eigenvalue, the censoring horizon is
\begin{equation}
H(D)=\max\{8000,5/k_{\mathrm{EK}}(D)\},\qquad
k_{\mathrm{EK}}(D)=\frac{\lambda_+(s)}{2\pi}
\sqrt{\frac{\det\nabla^2\Phi(a)}{|\det\nabla^2\Phi(s)|}}\,e^{-\Delta\Phi/D}.
\label{eq:s1_ek}
\end{equation}
This gives $H=8000$ throughout. Each trajectory contributes exposure $T_m$ until its first event or $H$. With target indicator $\delta_m$, the constant-hazard estimate is
\begin{equation}
\widehat k_D=N_D/T_D,\qquad N_D=\sum_m\delta_m,\qquad T_D=\sum_m T_m .
\label{eq:s1_rate_estimator}
\end{equation}
The 33,600 primary trajectories (eight independent batches of 300 per exit and noise level) and 14,400 robustness trajectories all stayed within $[-8,8]^2$ (48,000 total).
Each primary fit cell records at least 2,340 target events ($97.5\%$ of 2,400), with 18,988 of 19,200 across the fit window ($98.90\%$).

\subsection{Primary Barrier-Slope Inference}
\label{app:s1_inference}

At the four lowest noise levels ($q\ge6$), we estimate the slope and intercept by weighted least squares. We weight by target count and approximate the pointwise rate error as follows.
\begin{align}
\log\widehat k_{D_j}&=\alpha+\beta/D_j+\epsilon_j,\qquad w_j=N_{D_j},\\
\operatorname{SE}(\widehat k_D)&\approx\sqrt{N_D}/T_D.
\end{align}
For slope inference, we resample the eight whole batches within each level and refit 2,000 times. Table~\ref{tab:s1_primary} gives the 2.5th and 97.5th percentiles. Weighted lack-of-fit tests with two residual degrees of freedom give $p=0.525$ and $0.629$ for the deep and right exits.

\begin{table}[!htbp]
\caption{\textbf{Primary escape-rate slopes.} Both exits follow a nearly linear trend in $1/D$. Relative errors compare the free slope estimates with $-\Delta\Phi$.}
\label{tab:s1_primary}
\centering
\small
\begin{tabular}{lrrrrr}
\toprule
Exit & $-\Delta\Phi$ & $\widehat\beta$ & 95\% interval & Rel. error & $R^2$ \\
\midrule
Deep  & $-1.06035$ & $-1.00256$ & $[-1.02836,-0.97487]$ & $5.45\%$ & $0.999751$ \\
Right & $-0.35918$ & $-0.35866$ & $[-0.36578,-0.35161]$ & $0.14\%$ & $0.999841$ \\
\bottomrule
\end{tabular}
\end{table}

\subsection{Numerical Robustness and Finite-Noise Effects}
\label{app:s1_robustness}

We halve $\Delta t$ for each exit and separately initialize the deep exit from $\mathcal N(a_d,D[\nabla^2\Phi(a_d)]^{-1})$. Accepted starts lie below the saddle energy, on the source side of the saddle hyperplane and closest to $a_d$ among the minima. After 50 unsuccessful rounds we use $a_d$. Each of the three checks uses eight batches of 150 per fit level. Independent slope standard errors give normal intervals for $\Delta\beta=\widehat\beta_{\rm audit}-\widehat\beta_{\rm primary}$. All intervals include zero and lie within the equivalence band, and both deep-exit estimates move closer to theory (Table~\ref{tab:s1_robustness}).

\begin{table}[!htbp]
\caption{\textbf{Slope sensitivity to time step and initial conditions.} Each interval for the change lies inside $\pm0.1\Delta\Phi$.}
\label{tab:s1_robustness}
\centering
\small
\begin{tabular}{lrrr}
\toprule
Audit & $\widehat\beta$ & 95\% interval for $\beta$ & 95\% interval for $\Delta\beta$ \\
\midrule
Deep, half step & $-1.02722$ & $[-1.06149,-0.99246]$ & $[-0.06860,0.01928]$ \\
Deep, harmonic init. & $-1.04756$ & $[-1.08580,-1.00667]$ & $[-0.09303,0.00305]$ \\
Right, half step & $-0.35934$ & $[-0.37112,-0.34761]$ & $[-0.01451,0.01316]$ \\
\bottomrule
\end{tabular}
\end{table}

\begin{figure}[!htbp]
\centering
\includegraphics[width=\linewidth]{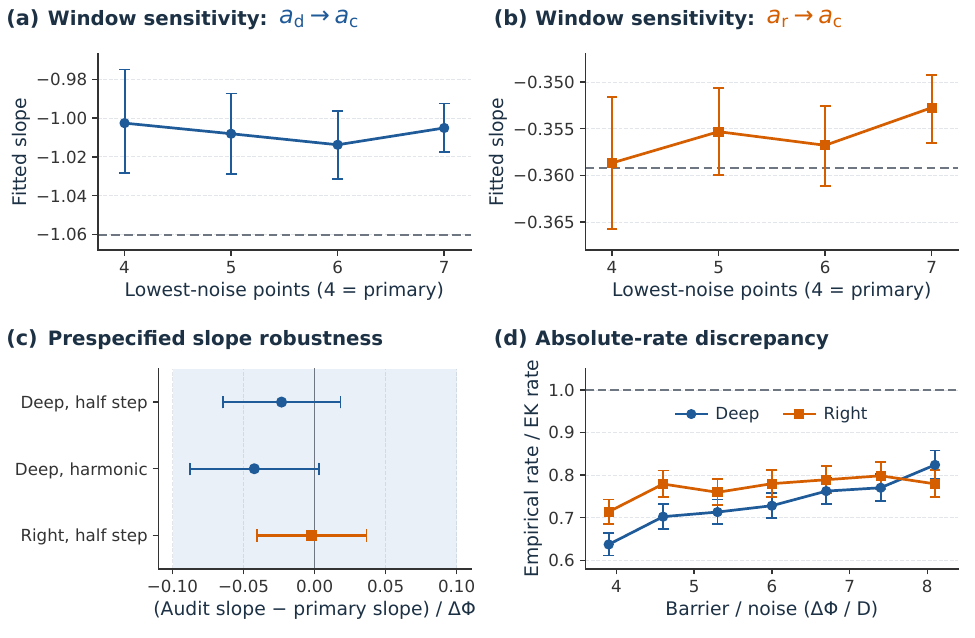}
\caption{\textbf{Diagnostics for free-time escape scaling.}
(a,b)~Fitted slopes for the deep and right exits across four nested low-noise windows. Horizontal lines mark $-\Delta\Phi$.
(c)~Each audit slope is compared with its primary estimate. The difference is normalized by the corresponding barrier, so the shaded band represents the prespecified equivalence margin of $\pm0.1\Delta\Phi$ in slope units.
(d)~Empirical-to-Eyring--Kramers rate ratios across all seven noise levels.
The barrier slopes are stable under window, time-step, and initialization changes, whereas the absolute rates show a consistent finite-noise prefactor offset.}
\label{fig:s1_diagnostics}
\end{figure}

The slopes range from $-1.01373$ to $-1.00256$ (deep) and $-0.35866$ to $-0.35274$ (right) across all four nested low-noise windows of four to seven points, confirming stability to window choice. To assess finite-noise curvature, we fit all seven points to
\begin{equation}
\log\widehat k_D=\alpha+\beta/D+cD+\epsilon_D.
\end{equation}
The fitted slopes are $-1.03324$ $[-1.09238,-0.97393]$ and $-0.37371$ $[-0.38998,-0.35739]$ (95\% intervals, scaled condition number $9.47$). The deep-exit interval now covers the barrier slope. In the primary window, empirical/EK rate ratios of $0.73$--$0.82$ and $0.78$--$0.80$ locate the larger discrepancy in the absolute rate scale (Figure~\ref{fig:s1_diagnostics}).

\FloatBarrier

\clearpage
\section{Fixed-Time Path Probabilities and Channel Use}
\label{app:s2}

\subsection{Two Channels with Equal Barriers}

We isolate the contribution of transverse curvature in Section~\ref{sec:s2} by matching saddle energies before evaluating any path probabilities. The potential is
\begin{align}
\Phi(x,y)&=\tfrac14(x^2-1)^2+\tfrac{\beta}{2}y^2+h\,e^{-x^2/(2\sigma_x^2)}q(y),\label{eq:s2_potential}\\
q(y)&=1-A_u e^{-(y-y_u)^2/(2s_u^2)}-A_\ell e^{-(y-y_\ell)^2/(2s_\ell^2)} .
\end{align}
With $(\beta,h,\sigma_x)=(.35,.45,.22)$, $(y_u,y_\ell)=(.55,-.55)$, $(s_u,s_\ell)=(.10,.28)$ and $A_\ell=.85$, a scalar root solve gives $A_u=.8564413124$. A search over $[-2,2]\times[-1.8,1.8]$ identifies two minima and two index-one saddles. Both saddles connect the same minima by gradient descent. For $L=1+x^2+y^2$, the leading terms of $\mathcal L_D L$ are $-2x^4-2\beta y^2$ and the Gaussian contribution is bounded. Thus $\mathcal L_D L\le c_D L$ as required by Assumption~\ref{ass:well_posedness}, and the localization in Appendix~\ref{app:om_derivation} applies.

\begin{table}[!htbp]
\caption{\textbf{Equal-barrier geometry and fixed physical scales.}  The positive
Hessian eigenvalue gives the stable-direction curvature at each saddle.}
\label{tab:s2_geometry}
\centering
\small
\begin{tabular}{lrrrr}
\toprule
Object & $x$ & $y$ & $\Phi$ or $\Delta\Phi$ & Hessian eigenvalues \\
\midrule
Source $a$ & $-1.000133$ & $-0.000036$ & $0.00001285$ & $(0.34993,2.00601)$ \\
Target $b$ & $ 1.000133$ & $-0.000036$ & $0.00001285$ & $(0.34993,2.00601)$ \\
Upper saddle & $0$ & $0.544978$ & $0.36686671$ & $(-2.34100,38.71092)$ \\
Lower saddle & $0$ & $-0.512882$ & $0.36686671$ & $(-2.46376,5.10116)$ \\
\midrule
Fixed scales & \multicolumn{2}{c}{$\tau=2.857681$, $T=3\tau=8.573044$}
& \multicolumn{2}{c}{$D=.32\Delta\Phi=.11739735$} \\
\bottomrule
\end{tabular}
\end{table}

\begin{figure}[!htbp]
\centering
\includegraphics[width=\linewidth]{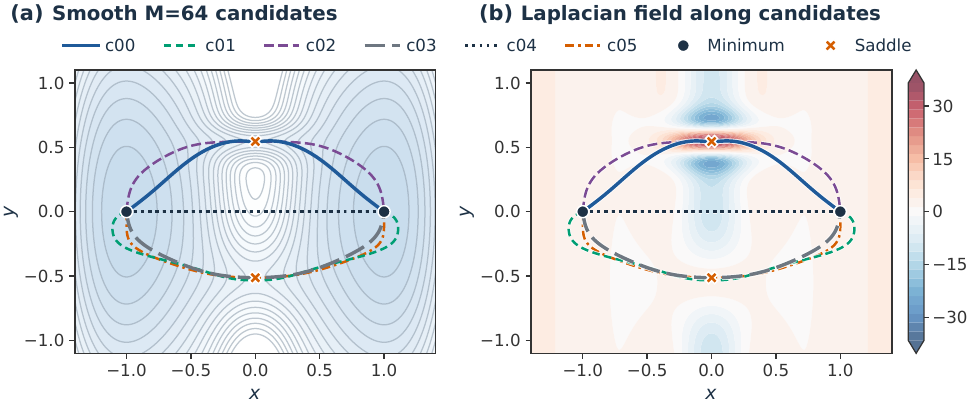}
\caption{\textbf{Fixed-time candidate geometry.}
(a)~Six smooth $M=64$ candidates on the equal-barrier potential.
(b)~The same paths over the Laplacian field that enters the full action through $-\frac12\int_0^T\Delta\Phi(\gamma(t))dt$.
Identical barrier heights coexist with a pronounced contraction contrast along the two channels.}
\label{fig:s2_candidates}
\end{figure}

We set $T=3\tau$ using the source relaxation time $\tau=1/\lambda_{\min}(\nabla^2\Phi(a))$. Equal barriers match the leading FW exponents, while the stable saddle curvatures differ by a factor of $7.5887$ (Table~\ref{tab:s2_geometry}). This contrast enters the full action through the Laplacian (Figure~\ref{fig:s2_candidates}).

\subsection{Candidate Paths and Basis Resolution}

For $s=t/T$ we impose endpoints exactly and differentiate the same expansion for physical velocity,
\begin{equation}
\gamma_M(s)=a+(b-a)s+\sum_{n=1}^M n^{-2}c_n\sin(n\pi s),\qquad c_n\in\mathbb R^2.
\label{eq:s2_sine_basis}
\end{equation}
We compare the full action in Eq.~(\ref{eq:om_action}) with its quadratic part
\begin{equation}
S_{\mathrm{quad},D}^{T}[\gamma]=\frac{1}{4D}\int_0^T\|\dot\gamma(t)+\nabla\Phi(\gamma(t))\|^2\,dt .
\label{eq:s2_truncated_action}
\end{equation}
For $M=48,64,80$, both L-BFGS searches use the same six starts spanning both channels and the straight path. Composite Gauss quadrature uses 64 panels of order eight, then 128 of order twelve for common-pool rescoring. All 36 solves meet the kinetically whitened gradient threshold $5\times10^{-4}$ and quadrature tolerance $10^{-4}$ nats. Rescoring preserves both winners.

At $M=64$ we retain the upper and lower full-action paths ($c00,c01$), their quadratic counterparts ($c02,c03$), the straight path ($c04$) and a smooth projection of the saddle path ($c05$). At $M=80$, the full-action winner stays in the upper channel, with action change $0.0372$ nats and maximum displacement $0.00679\|b-a\|$. Higher modes contribute $0.00179$ of its velocity energy. The quadratic winner remains in the lower channel, with action change under $5\times10^{-14}$ nats.

\subsection{Independent Moving-Tube PDE}

In moving coordinates $Y_t=X_t-\gamma(t)$, the drift is
\begin{equation}
b_\gamma(t,y)=-\nabla\Phi(\gamma(t)+y)-\dot\gamma(t).
\end{equation}
The survival probability $Z_\varepsilon(\gamma)=u_\gamma(0,0)$ follows directly from the backward equation
\begin{align}
-\partial_tu_\gamma&=D\Delta_yu_\gamma+b_\gamma\cdot\nabla_yu_\gamma, &&\|y\|<\varepsilon,\label{eq:s2_tube_pde}\\
u_\gamma(t,y)&=0, &&\|y\|=\varepsilon,\quad t<T,\\
u_\gamma(T,y)&=1, &&\|y\|<\varepsilon .
\end{align}
Scaling $y=\varepsilon z$ fixes the unit disk. Odd Cartesian grids include the origin, and Shortley--Weller distances resolve the circular boundary. We integrate the sparse system by implicit backward differentiation, removing the principal Brownian decay and restoring it analytically in $\log Z$. This calculation uses only the drift, diffusion and tube geometry.

\begin{table}[!htbp]
\caption{\textbf{Independent PDE calibration envelope.}  Entries are the
worst absolute log-probability errors and two-finest-grid changes within each
stage; parentheses give the prespecified gate.}
\label{tab:s2_pde_calibration}
\centering
\small
\begin{tabular}{lrrr}
\toprule
Calibration regime & Tested $(q,|\alpha|)$ & Analytic error & Grid change \\
\midrule
Brownian disk & $q=1,10,40;\ \alpha=0$ & $0.02010\;(0.05)$ & $0.01545\;(0.03)$ \\
Constant drift & $q=10,40;\ |\alpha|\le6$ & $0.04923\;(0.12)$ & $0.03816\;(0.10)$ \\
Long horizon & $(70,4),(101,3.5),(158,3)$ & $0.06981\;(0.12)$ & $0.03071\;(0.10)$ \\
Radius extension & $(280,2.25)$ & $0.10658\;(0.12)$ & $0.04685\;(0.10)$ \\
\bottomrule
\end{tabular}
\end{table}

Independent disk Bessel series calibrate zero and constant drift through $q=DT/\varepsilon^2=280$ (Table~\ref{tab:s2_pde_calibration}). Sign and rotation checks agree within $8\times10^{-12}$ nats through $q=158$ and $10^{-10}$ at $280$. Every second-order nonuniform stencil passes the killed-generator checks (nonnegative off-diagonals, nonpositive row sums, strict boundary killing). The maximum cell P\'eclet number is $0.0511$ against a ceiling of $0.25$.

\subsection{Radius Dependence and Zero-Radius Extrapolation}

For $\varepsilon=r\|b-a\|$, set $R_\varepsilon(c)=\log Z_\varepsilon(c)-\log Z_\varepsilon(c04)$. The 97 and 129 grids preserve $c00>c03>c04$ across all five prespecified radii, even as individual log probabilities approach $-1.6\times10^3$ (Table~\ref{tab:s2_radius_ladder}).

\begin{table}[!htbp]
\caption{\textbf{Moving-tube radius ladder.}  Ratios use the $129$ embedding grid and
the straight reference.  $\delta_{\rm grid}$ is the maximum paired grid change over
$c00,c03,c04$ at that radius.}
\label{tab:s2_radius_ladder}
\centering
\small
\begin{tabular}{rrrrrr}
\toprule
$r$ & $\varepsilon$ & $q$ & $R_\varepsilon(c00)$ & $R_\varepsilon(c03)$ & $\delta_{\rm grid}$ \\
\midrule
.08 & .160021 &  39.304 &  60.1962 & 17.0692 & .00442 \\
.06 & .120016 &  69.874 &  85.4976 & 17.4380 & .01036 \\
.05 & .100013 & 100.619 &  99.5318 & 17.5811 & .01608 \\
.04 & .080011 & 157.217 & 113.3804 & 17.6973 & .02268 \\
.03 & .060008 & 279.496 & 125.8722 & 17.7870 & .02923 \\
\bottomrule
\end{tabular}
\end{table}

\begin{figure}[!htbp]
\centering
\includegraphics[width=\linewidth]{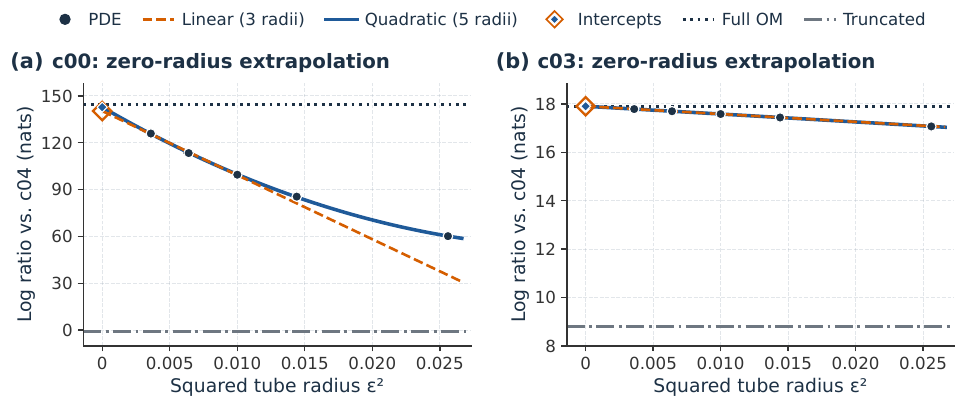}
\caption{\textbf{Extrapolation to zero radius for (a) $c00$ and (b) $c03$ relative to $c04$.} Error bars show PDE sensitivity. Diamonds mark the intercepts of the linear fit on the three smallest radii (dashed) and the quadratic fit on all five (solid). Dotted and dash-dot lines give the full and truncated limits. The two $c00$ residuals are $-4.152$ and $-1.731$ nats (Table~\ref{tab:s2_extrapolation}).}
\label{fig:s2_extrapolation}
\end{figure}

The full-OM limits for $c00,c03$ are $144.4342,17.9076$ nats, compared with $-0.8369,8.7963$ under truncation. Changing from a linear fit in $\varepsilon^2$ on the three smallest radii to a quadratic fit on all five shifts the intercepts by $2.4204$ and $0.0010$ nats in absolute value (Figure~\ref{fig:s2_extrapolation}). Table~\ref{tab:s2_extrapolation} reports extrapolation residuals separately from propagated PDE grid and tolerance sensitivities.

\begin{table}[!htbp]
\caption{\textbf{Zero-radius log ratios relative to $c04$.} Residuals subtract the full-OM limit from each intercept. PDE sensitivity propagates only the paired grid and strict-repeat changes.}
\label{tab:s2_extrapolation}
\centering
\small
\setlength{\tabcolsep}{4pt}
\begin{tabular}{llrrr}
\toprule
Path & Extrapolation & Intercept & Residual & PDE sensitivity \\
\midrule
$c00$ & Linear, smallest 3 & $140.2825$ & $-4.1517$ & $0.0603$ \\
      & Quadratic, all 5  & $142.7029$ & $-1.7313$ & $0.0624$ \\
$c03$ & Linear, smallest 3 & $17.9029$ & $-0.0047$ & $0.0120$ \\
      & Quadratic, all 5  & $17.9019$ & $-0.0057$ & $0.0145$ \\
\bottomrule
\end{tabular}
\end{table}

\FloatBarrier
\subsection{Six-Path Ranking and Numerical Stability}

At $r=.03$, the 97- and 129-grid solves and the strict 129-grid repeat reproduce all 15 pairwise full-action comparisons (Table~\ref{tab:s2_six_candidates}),
\begin{equation}
c00>c02>c01>c03>c05>c04.
\end{equation}
Truncation gives $c03>c02>c05>c01>c04>c00$. The PDE lead of $80.5568$ nats exceeds both the 1-nat threshold and twice the combined sensitivity of the top two paths ($0.0811$ nats). Maximum grid and tolerance shifts are $0.02924<0.1$ and $1.57\times10^{-4}<0.05$ nats.

\begin{table}[!htbp]
\caption{\textbf{Complete six-path comparison at $r=.03$.}  PDE entries are
strict-solve log tube-probability ratios relative to $c04$; $\delta_{\rm num}$
is the maximum of the paired grid and strict-repeat changes.}
\label{tab:s2_six_candidates}
\centering
\small
\begin{tabular}{llrrrr}
\toprule
Path & Construction & PDE ratio & $\delta_{\rm num}$ & Full OM & Truncated \\
\midrule
$c00$ & full, upper       & 125.8721 & .02924 & 144.4342 & $-.8369$ \\
$c02$ & truncated, upper  &  45.3153 & .01133 &  49.2004 &  8.7485 \\
$c01$ & full, lower       &  18.9508 & .00517 &  19.0933 &  7.7249 \\
$c03$ & truncated, lower  &  17.7870 & .00486 &  17.9076 &  8.7963 \\
$c05$ & projected MEP     &  16.8534 & .00461 &  16.9573 &  8.4189 \\
$c04$ & straight          &   0.0000 & $<10^{-11}$ & 0.0000 & 0.0000 \\
\bottomrule
\end{tabular}
\end{table}

\subsection{Reference Tubes and Ensemble Channel Use}
\label{app:s2_route_ensemble}

\begin{figure}[!htbp]
\centering
\includegraphics[width=\linewidth]{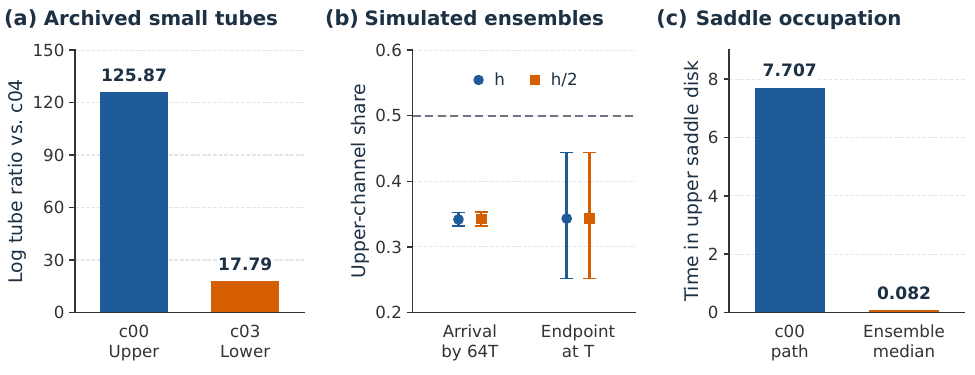}
\caption{\textbf{Reference tubes and channel use.} (a)~Log tube ratios relative to $c04$ at $r=.03$. (b)~Conditional upper-channel shares for first arrival by $64T$ and endpoint selection at $T$ (core radius $0.20$, last crossing, exact pointwise 95\% intervals). (c)~Time within $0.10$ of the upper saddle over $[0,T]$ for $c00$ versus the median time among fine-step upper-channel trajectories under endpoint selection.}
\label{fig:s2_route_ensemble}
\end{figure}

For $\gamma,\eta$ ending at $b$ and $\varepsilon\le r_{\rm core}$, both tubes lie in $E_T=\{X_T\in B_{r_{\rm core}}(b)\}$. For positive denominators,
\begin{equation}
\frac{\mathbb P_a(B_\varepsilon(\gamma)\mid E_T)}{\mathbb P_a(B_\varepsilon(\eta)\mid E_T)}
=
\frac{\mathbb P_a(B_\varepsilon(\gamma))}{\mathbb P_a(B_\varepsilon(\eta))}.
\label{eq:s2r_terminal_conditioning}
\end{equation}
Conditioning preserves tube ratios. Channel shares aggregate entire families of paths (Figure~\ref{fig:s2_route_ensemble}).

From $a$ at $T=8.5730441648$, $D=0.1173973476$, we simulate 16 batches of 1,024 independent Euler--Maruyama pairs. Each coarse step $h=T/8574$ uses two fine standard normals summed and divided by $\sqrt2$. We select endpoints in the target disk at $T$, also tracking the first eight batches to first entry by $64T$ and censoring nonarrivals. On each excursion from the last source visit to target entry, the sign of $y$ at the last left-to-right crossing of $x=0$ labels the channel.

\begin{table}[!htbp]
\centering
\small
\setlength{\tabcolsep}{3pt}
\caption{\textbf{Primary channel counts at $r_{\mathrm{core}}=0.20$.} The channel rule is the last left-to-right crossing. Upper/lower counts partition the selected paths. Percentages and interval endpoints in the final column are conditional upper-channel shares; terminal nonselection is not right censoring.}
\label{tab:s2_route_ensemble}
\begin{tabular}{llrrcrl}
\toprule
Event & Step & Releases & Selected & Upper/lower & Censored & Share [pointwise $95\%$] \\
\midrule
First arrival & $h$ & 8,192 & 7,988 & 2,730/5,258 & 204 & $34.18\%\;[33.14,35.23]$ \\
First arrival & $h/2$ & 8,192 & 7,987 & 2,737/5,250 & 205 & $34.27\%\;[33.23,35.32]$ \\
Endpoint & $h$ & 16,384 & 102 & 35/67 & $--$ & $34.31\%\;[25.19,44.37]$ \\
Endpoint & $h/2$ & 16,384 & 102 & 35/67 & $--$ & $34.31\%\;[25.19,44.37]$ \\
\bottomrule
\end{tabular}
\end{table}

Table~\ref{tab:s2_route_ensemble} gives exact Clopper--Pearson intervals conditional on selection. Bonferroni correction over eight tests gives fine-step lower bounds of $62.623\%$ for lower-channel arrivals among all releases and $51.778\%$ among selected endpoints. Assigning all 205 censored paths to the upper channel gives $35.913\%$ of releases. Over $[0,T]$, segment intersections with the radius-$0.10$ upper saddle disk give $7.70695$ time units for $c00$ versus a median $0.08225$ for 35 upper-channel endpoints. The first-arrival median is $0.08481$ over the successful excursion.

Across core radii $0.10,0.20,0.30$, first and last crossings and both steps, upper shares for first arrival span $34.15\%$--$34.44\%$. At $0.20$ with last crossings, halving the step shifts this share by $+0.09192$~pp (20 discordances in 8,192 pairs). All 16,384 endpoint classifications agree ($35/102$ upper at both steps). The smallest disk selects 29 endpoints, with both intervals spanning $50\%$.

\FloatBarrier

\clearpage
\section{Normalized Choice among Direct Exits}
\label{app:s3}

\subsection{Fixed Centers and Direct Neighbors}

Section~\ref{sec:s3} varies the barriers while holding component geometry fixed. For $G\in\{G0,G1\}$,
\begin{equation}
p_G(x)=\sum_{q\in\{S,E,U,L,R\}} w_q^G\mathcal N(x;\mu_q,\Sigma_q),
\qquad \Phi_G(x)=-\log p_G(x).
\label{eq:s3_gmm}
\end{equation}
To obtain $G1$, we multiply the raw weight of $U$ by $1.5$ and renormalize (Table~\ref{tab:s3_gmm}). Basin assignments, barriers and minimum-distance controls use the numerically refined mixture modes, which can shift slightly under reweighting.

\begin{table}[!htbp]
\caption{\textbf{Frozen five-component Gaussian mixture.} Covariances are written as
$[\Sigma_{11},\Sigma_{12};\Sigma_{21},\Sigma_{22}]$.}
\label{tab:s3_gmm}
\centering
\small
\begin{tabular}{cllrr}
\toprule
State & $\mu_q$ & $\Sigma_q$ & $w_q^{G0}$ & $w_q^{G1}$ \\
\midrule
$S$ & $(0,0)$ & $[.1444,0;0,.1444]$ & .24000 & .21918 \\
$E$ & $(1.4,0)$ & $[.1764,0;0,.0900]$ & .19000 & .17352 \\
$U$ & $(-.8,1.25)$ & $[.1252,-.03949;-.03949,.1708]$ & .19000 & .26027 \\
$L$ & $(-.8,-1.25)$ & $[.1444,0;0,.1156]$ & .19000 & .17352 \\
$R$ & $(2.8,0)$ & $[.1444,0;0,.1444]$ & .19000 & .17352 \\
\bottomrule
\end{tabular}
\end{table}

Hessian signatures and both descent branches of each index-one saddle fix $\mathcal C(S)=\{E,U,L\}$ before sampling. In both landscapes $R$ adjoins only $E$ (Figure~\ref{fig:s3_exit_graph}). Reweighting moves the lowest direct barrier from $E$ to $U$ (Table~\ref{tab:s3_barriers}).

\begin{table}[!htbp]
\caption{\textbf{Verified direct saddles and barriers.}  The two Hessian
eigenvalues have opposite signs for every channel, and
$\Delta\Phi_{Sb}=\Phi(s_{Sb})-\Phi(S)$.}
\label{tab:s3_barriers}
\centering
\small
\begin{tabular}{llrrr}
\toprule
Landscape & Exit & Saddle $(x,y)$ & $\operatorname{eig}(\nabla^2\Phi)$ & $\Delta\Phi_{Sb}$ \\
\midrule
$G0$ & $E$ & $( 0.698300,\ 0.000019)$ & $(-13.0038,\ 9.2209)$ & 0.899097 \\
$G0$ & $U$ & $(-0.410235,\ 0.621678)$ & $(-13.8050,\ 8.5474)$ & 1.073286 \\
$G0$ & $L$ & $(-0.386436,\!-0.673172)$ & $(-23.3871,\ 7.1331)$ & 1.432513 \\
$G1$ & $E$ & $( 0.698315,\ 0.000029)$ & $(-13.0053,\ 9.2206)$ & 0.900443 \\
$G1$ & $U$ & $(-0.375284,\ 0.566692)$ & $(-13.5925,\ 8.4235)$ & 0.850547 \\
$G1$ & $L$ & $(-0.386465,\!-0.673171)$ & $(-23.3894,\ 7.1320)$ & 1.433844 \\
\bottomrule
\end{tabular}
\end{table}

\subsection{Quasi-Stationary Initialization and First Exits}

Both landscapes use the same absolute noise levels, set by $\min_b\Delta\Phi^{G0}_{Sb}/D\in\{2.5,3.2,3.9,4.6,5.3\}$, and the same horizon of five leading $G0$ EK mean residence times at each $D$. Euler--Maruyama uses $\delta t=8.0838\times10^{-5}$ with local relaxation scale $\tau=0.151106$.

In each cell, five independent Fleming--Viot populations of 1,600 particles start from $\mathcal N(m_S,DH_S^{-1})$ restricted to the source basin, where $m_S$ and $H_S$ are its minimum and Hessian. Cloning survivors at absorption approximates the quasi-stationary law. Changes between $30\tau$ and $40\tau$ in whitened means, covariance, marginal distribution functions and the bivariate histogram meet the specified tolerances. At $40\tau$, the minimum ancestor count and lineage effective sample size are 393 and 218, both above 100.

\begin{figure}[!htbp]
\centering
\includegraphics[width=\linewidth]{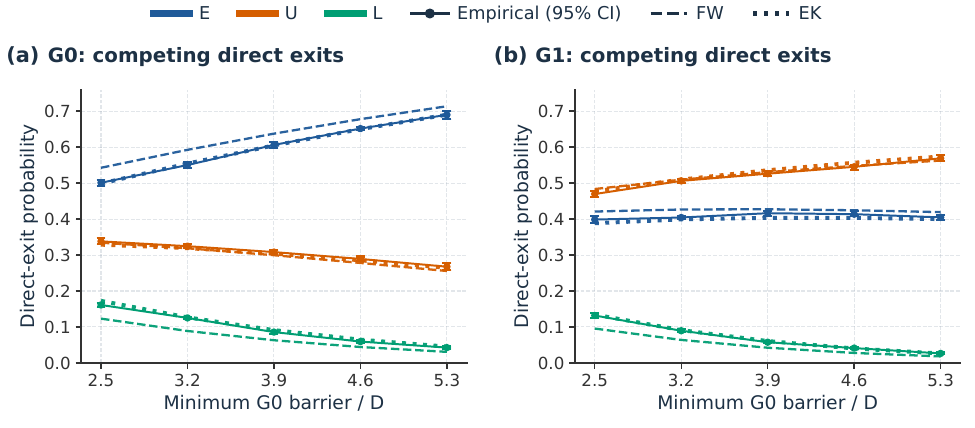}
\caption{\textbf{Complete normalized competing-exit curves.}
For (a)~$G0$ and (b)~$G1$, solid lines with markers show empirical direct-exit probabilities with $95\%$ whole-batch bootstrap intervals. Dashed and dotted lines give prefactor-free Freidlin--Wentzell (FW) and Eyring--Kramers (EK) predictions, respectively. Noise decreases to the right on the shared grid. The ranking reversal at the middle noise level in Fig.~\ref{fig:s3_exit_graph} persists and strengthens toward lower noise, while the low-probability $L$ channel remains resolved in every cell.}
\label{fig:s3_probabilities_full}
\end{figure}

Each population supplies one independent batch of 3,200 releases with independent driving noise. We record the first grid departure from the deterministic basin of $S$, using a verified interior core to skip redundant basin checks. The ten cells of 16,000 yield 159,983 direct exits, 17 right-censored releases, zero numerical failures and zero direct exits to $R$. Figure~\ref{fig:s3_probabilities_full} conditions on valid direct exits.

\subsection{Barrier Differences, Calibration and Intervention}

\begin{figure}[!htbp]
\centering
\includegraphics[width=\linewidth]{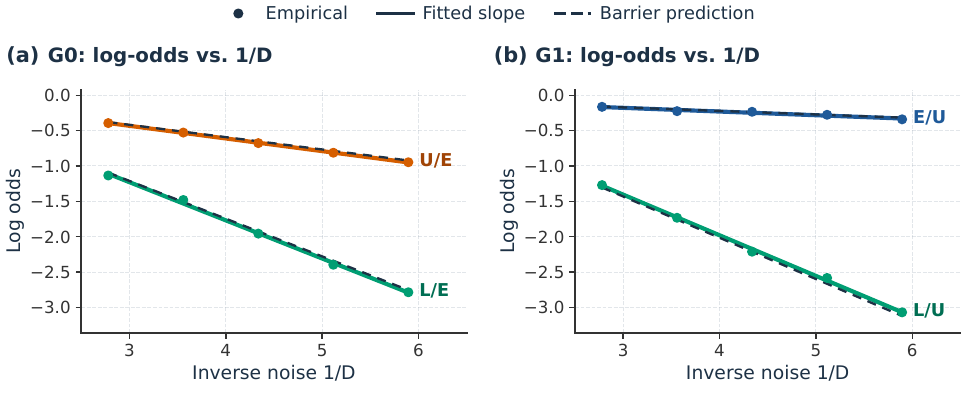}
\caption{\textbf{Complete barrier-difference log-odds analysis.}
Empirical log-odds for both nonreference exits are measured relative to (a)~$E$ in $G0$ and (b)~$U$ in $G1$. For each pair, we plot the unconstrained slope estimate and the barrier-difference prediction with a common intercept to compare slopes. Table~\ref{tab:s3_slopes} reports the corresponding fitted and theoretical slopes with 95\% whole-batch bootstrap intervals.}
\label{fig:s3_slopes_full}
\end{figure}

For $V_{\rm dir}(S,b)=2\Delta\Phi_{Sb}$ the two predictions normalize over the same neighbors,
\begin{align}
P_D^{\rm FW}(b\mid S)&\propto e^{-\Delta\Phi_{Sb}/D},\\
P_D^{\rm EK}(b\mid S)&\propto\kappa_{Sb} e^{-\Delta\Phi_{Sb}/D}.
\end{align}
Writing $H_s=\nabla^2\Phi(s)$ at $s=s_{Sb}$, the first-exit prefactor for one saddle is
\begin{equation}
\kappa_{Sb}=\frac{|\lambda_-(s)|}{\pi}\sqrt{\frac{\det H_S}{|\det H_s|}} .
\label{eq:s3_ek_prefactor}
\end{equation}
We sum rates across saddles to a common destination. For reference exit $r$, the common normalization cancels, giving
\begin{equation}
\log\frac{P_D(b\mid S)}{P_D(r\mid S)}
=\log\frac{\kappa_{Sb}}{\kappa_{Sr}}
-\frac{\Delta\Phi_{Sb}-\Delta\Phi_{Sr}}{D}+o(1),
\label{eq:s3_logodds}
\end{equation}
We fit log odds against $1/D$ at all five levels, using inverse-variance weights from exit counts. We resample the five batch slots jointly across the curve 10,000 times, pairing $G0/G1$ slots for interventions. All four predicted slopes lie within their intervals (Table~\ref{tab:s3_slopes}, Figure~\ref{fig:s3_slopes_full}).

\begin{table}[!htbp]
\caption{
\textbf{Barrier differences predict normalized log-odds slopes.}
Reference exits are $E$ in $G0$ and $U$ in $G1$. Theory is $-[\Delta\Phi_{Sb}-\Delta\Phi_{Sr}]$; unconstrained fits use the five shared noise levels. All four predictions lie within the 95\% whole-batch bootstrap intervals (maximum relative error $4.42\%$).
}
\label{tab:s3_slopes}
\centering
\small
\begin{tabular}{llrrr}
\toprule
Landscape & Log-odds & Theory & Estimate (95\% CI) & Rel. error \\
\midrule
$G0$ & $U/E$ & $-0.17419$ & $-0.17892\;[-0.20592,-0.15789]$ & $2.72\%$ \\
$G0$ & $L/E$ & $-0.53342$ & $-0.53940\;[-0.55790,-0.52009]$ & $1.12\%$ \\
$G1$ & $E/U$ & $-0.04990$ & $-0.05210\;[-0.07060,-0.03352]$ & $4.42\%$ \\
$G1$ & $L/U$ & $-0.58330$ & $-0.57443\;[-0.61508,-0.52596]$ & $1.52\%$ \\
\bottomrule
\end{tabular}
\end{table}

\begin{figure}[!htbp]
\centering
\includegraphics[width=\linewidth]{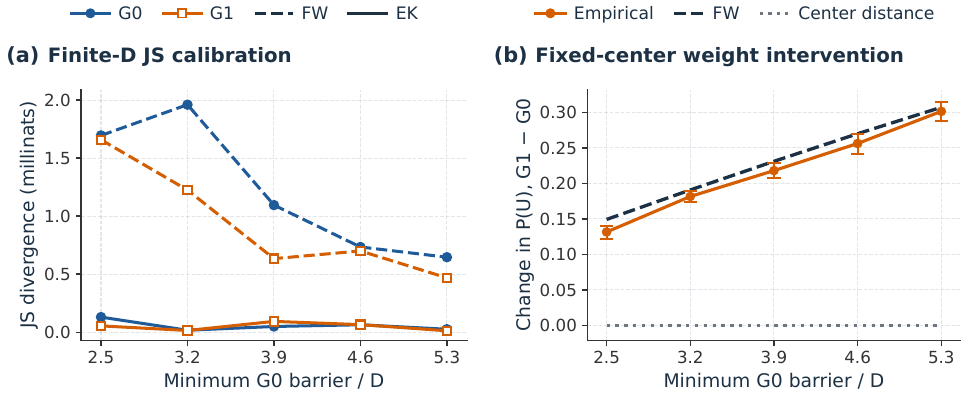}
\caption{\textbf{Finite-noise calibration and intervention.}
(a)~Jensen--Shannon divergence in millinats for FW and EK predictions across the frozen noise grid on the common direct set $\{E,U,L\}$.
(b)~Change in the exit probability of $U$ under the fixed-center weight intervention. Empirical changes with paired whole-batch intervals are compared with FW and a distance-only component-center score.
FW captures the direction and strengthening of the effect, while the distance-only score remains invariant because the component centers are unchanged.}
\label{fig:s3_calibration}
\end{figure}

At middle noise, curvature reduces Jensen--Shannon (JS) divergence from $1.095\times10^{-3}$ to $4.997\times10^{-5}$ in $G0$ and from $6.343\times10^{-4}$ to $9.381\times10^{-5}$ in $G1$. Across increasing barrier-to-noise ratios, the intervention raises $P_D(U\mid S)$ by $0.132,0.182,0.218,0.256,0.301$, each with a positive paired interval. The mean change is $0.218$ $[0.212,0.222]$ versus zero for fixed-center distance (Figure~\ref{fig:s3_calibration}).

For the support check, let $\sigma_{\rm dist}=1.4821586100$ be the median $G0$ distance from $m_S$ to its three direct neighbors. Normalize the mode-distance score on $A$ by
\begin{equation}
Q_A(b\mid S)
=
\frac{\exp[-\|m_b-m_S\|^2/(2\sigma_{\mathrm{dist}}^2)]}
{\sum_{c\in A}\exp[-\|m_c-m_S\|^2/(2\sigma_{\mathrm{dist}}^2)]}.
\label{eq:s3_distance_control}
\end{equation}
Expanding $A_0=\mathcal C(S)$ to $A_1=A_0\cup\{R\}$ assigns $Q_R=Q_{A_1}(R\mid S)$ to $R$. For every observed $b\in A_0$, the per-exit negative log-likelihood (NLL) changes by a fixed amount,
\begin{equation}
Q_{A_1}(b\mid S)=(1-Q_R)Q_{A_0}(b\mid S),\qquad
\mathrm{NLL}_{A_1}-\mathrm{NLL}_{A_0}=-\log(1-Q_R).
\label{eq:s3_support_normalization}
\end{equation}
This change in normalization alone accounts for the increase of about $0.0875$ nats in every cell.

\subsection{Similarity Controls at Held-Out Noise Levels}
\label{app:s3_similarity_controls}

All methods score the same 159,983 direct exits on $A_0$. Write $a_G=m_S^G$ and $\delta_b=a_G-\mu_b$. The four features compare centers, refined modes and target-component geometry,
\begin{equation}
\begin{aligned}
 f_b^{\rm cen}&=-\|\mu_b-\mu_S\|^2/(2\sigma_{\rm dist}^2),&
 f_b^{\rm min}&=-\|m_b^G-a_G\|^2/(2\sigma_{\rm dist}^2),\\
 f_b^{\rm Mah}&=-\tfrac12\delta_b^\top\Sigma_b^{-1}\delta_b,&
 f_b^{\rm dens}&=f_b^{\rm Mah}-\tfrac12\log\det\Sigma_b-\log(2\pi).
\end{aligned}
\label{eq:s3_similarity_features}
\end{equation}
For each feature, the two calibrated scores use $r_v(D)=1$ or $0.23053779498/D$ (median noise over $D$),
\begin{equation}
s_b^{(v)}=r_v(D)[\alpha\log w_b^G+\beta f_b(G)],\qquad
q_b^{(v)}=\frac{\exp s_b^{(v)}}{\sum_{c\in A_0}\exp s_c^{(v)}},\qquad \alpha,\beta\ge0.
\label{eq:s3_similarity_scores}
\end{equation}
The six fixed rules use uniform or weight-only scores, or center or mode distances with and without log weights. In each post hoc leave-one-noise-level-out fold we hold out both landscapes together. The controls have a training advantage in this design. They minimize pooled NLL on both $G0$ and $G1$ at the other four levels, with shared coefficients across the eight training cells. FW and EK use only the geometry, with no fit to release counts.

For $\Delta p_D=p_{G1,D}(U)-p_{G0,D}(U)$, the mean absolute intervention error in percentage points is
\begin{equation}
\operatorname{MAE}_U(q)=\frac{100}{5}\sum_{\ell=1}^{5}
\left|\Delta q_{D_\ell}-\Delta\widehat p_{D_\ell}\right|,
\label{eq:s3_intervention_mae}
\end{equation}
We enumerate the $5^5$ matched-batch draws as 126 multiplicity patterns with their exact weights. Refitting all eight controls in every fold gives 5,040 fits (maximum projected gradient $1.35\times10^{-8}$). Nominal pointwise 95\% percentile intervals use the five-noise MAE within each draw.

\begin{table}[!htbp]
\centering
\caption{\textbf{Complete common-support comparison.}
Every method predicts the same $E/U/L$ distribution and is scored on the same valid direct exits.
NLL and JS are ten-condition macro averages; intervention MAE is the five-noise average defined in Eq.~(\ref{eq:s3_intervention_mae}), in percentage points.
The eight calibrated controls use two fitted coefficients each; the fixed rules and FW/EK do not fit release counts.
Bold entries are the lowest values in each column.}
\label{tab:s3_similarity_full}
\small
\begin{tabular}{lrrr}
\toprule
Model & NLL $\downarrow$ & JS $\downarrow$ & MAE (pp) $\downarrow$ \\
\midrule
\multicolumn{4}{l}{\emph{Fixed reference rules}} \\
Uniform & 1.098612 & 0.061792 & 21.772 \\
Component weight only & 1.069618 & 0.053540 & 12.248 \\
Distance, centers & 1.089554 & 0.059362 & 21.772 \\
Distance, minima & 1.088656 & 0.059111 & 21.744 \\
Fixed weighted Luce, centers & 1.059232 & 0.050915 & 12.313 \\
Fixed weighted Luce, minima & 1.058452 & 0.050694 & 12.279 \\
\midrule
\multicolumn{4}{l}{\emph{Calibrated distance controls}} \\
Calibrated centers, shared & 0.931023 & 0.014025 & 12.374 \\
Calibrated centers, inverse-$D$ & 0.917492 & 0.009960 & 12.365 \\
Calibrated minima, shared & 0.927315 & 0.013041 & 11.918 \\
Calibrated minima, inverse-$D$ & 0.913473 & 0.008922 & 11.945 \\
\midrule
\multicolumn{4}{l}{\emph{Calibrated covariance-aware controls}} \\
Mahalanobis, shared & 0.917244 & 0.009766 & 13.405 \\
Mahalanobis, inverse-$D$ & 0.899088 & 0.005400 & 13.361 \\
Gaussian density, shared & 0.914090 & 0.008920 & 12.142 \\
Gaussian density, inverse-$D$ & 0.895159 & 0.004396 & 11.994 \\
\midrule
\multicolumn{4}{l}{\emph{Landscape predictions}} \\
FW & 0.882475 & 0.001082 & \textbf{1.188} \\
EK & \textbf{0.878157} & \textbf{0.000053} & 1.259 \\
\bottomrule
\end{tabular}
\end{table}

\begin{table}[!htbp]
\centering
\caption{\textbf{Paired NLL differences against every calibrated control.}
Entries are control minus landscape-model macro NLL with nominal pointwise $95\%$ matched-batch bootstrap intervals.
Positive differences favor FW or EK.
The adjacent count gives conditions with a strictly lower point-estimate NLL for that landscape model, not the number of individually significant comparisons.}
\label{tab:s3_similarity_gains}
\footnotesize
\setlength{\tabcolsep}{3pt}
\begin{tabular}{lrrrr}
\toprule
Control & FW gain [$95\%$ interval] & Cells & EK gain [$95\%$ interval] & Cells \\
\midrule
Calibrated centers, shared & $0.04855\;[0.04643,0.05029]$ & 9/10 & $0.05287\;[0.05121,0.05442]$ & 10/10 \\
Calibrated centers, inverse-$D$ & $0.03502\;[0.03335,0.03718]$ & 9/10 & $0.03934\;[0.03813,0.04091]$ & 10/10 \\
Calibrated minima, shared & $0.04484\;[0.04282,0.04659]$ & 9/10 & $0.04916\;[0.04758,0.05068]$ & 10/10 \\
Calibrated minima, inverse-$D$ & $0.03100\;[0.02940,0.03307]$ & 9/10 & $0.03532\;[0.03418,0.03681]$ & 10/10 \\
\midrule
Mahalanobis, shared & $0.03477\;[0.03227,0.03731]$ & 8/10 & $0.03909\;[0.03653,0.04160]$ & 10/10 \\
Mahalanobis, inverse-$D$ & $0.01661\;[0.01543,0.01782]$ & 5/10 & $0.02093\;[0.01955,0.02215]$ & 10/10 \\
Gaussian density, shared & $0.03161\;[0.02913,0.03414]$ & 8/10 & $0.03593\;[0.03338,0.03843]$ & 10/10 \\
Gaussian density, inverse-$D$ & $0.01268\;[0.01159,0.01381]$ & 5/10 & $0.01700\;[0.01568,0.01815]$ & 9/10 \\
\bottomrule
\end{tabular}
\end{table}

EK achieves lower NLL than each calibrated control in nine or all ten cells (Tables~\ref{tab:s3_similarity_full} and~\ref{tab:s3_similarity_gains}). Against the strongest by macro NLL, inverse-noise Gaussian density, FW wins the five $G0$ cells and EK wins nine cells overall. Their macro NLL gains are $0.01268$ and $0.01700$ nats. At middle noise in $G0$, the empirical $U/L$ probabilities are $0.3082/0.0857$, compared with $0.4290/0.0757$ for the control and $0.3040/0.0912$ for EK.

\paragraph{Intervention magnitude.} The measured mean increase in $P_D(U\mid S)$ is $0.21772$, compared with $0.09778$ for the control and $0.22960/0.23032$ for FW/EK. The landscape predictions reduce MAE by roughly an order of magnitude, from $11.994$ $[11.691,12.200]$ to $1.188$ $[0.818,1.760]$ and $1.259$ $[0.887,1.832]$ pp, respectively.

\subsection{Robustness of Direct-Exit Probabilities}

At middle noise in $G0$, each alternative uses five batches of 1,600. All alternative-minus-primary shifts and intervals fall inside the specified margins, with zero failures and zero direct departures to $R$ (Table~\ref{tab:s3_robustness}).

\begin{table}[!htbp]
\caption{\textbf{Competing-exit robustness.} Entries are probability shifts with 95\% whole-batch bootstrap intervals.}
\label{tab:s3_robustness}
\centering
\footnotesize
\begin{tabular}{lrrrr}
\toprule
Alternative & $E$ & $U$ & $L$ & Margin \\
\midrule
$\delta t/2$ & $-.0043\;[-.0138,.0056]$ & $.0025\;[-.0054,.0103]$ & $.0018\;[-.0061,.0097]$ & .03 \\
Half source core & $-.0095\;[-.0170,-.0020]$ & $.0044\;[.0012,.0078]$ & $.0051\;[-.0013,.0112]$ & .03 \\
Source minimum & $-.0046\;[-.0150,.0064]$ & $-.0015\;[-.0115,.0088]$ & $.0061\;[.0020,.0105]$ & .05 \\
\bottomrule
\end{tabular}
\end{table}
\FloatBarrier

\clearpage
\section{Direct Exits in a 512D Visual Representation}
\label{app:real_representation_case}

We use THINGS images \citep{hebart2019things} and frozen CLIP ViT-B/32 embeddings \citep{radford2021} to test whether learned visual representations support nondegenerate attractors and saddle connections. For each of $K=1{,}854$ concepts, normalizing the mean of nine training-image embeddings gives a prototype $\mu_k\in S^{511}$. The concept-balanced potential and spherical generator are
\begin{align}
U(z)&=-\log\left[K^{-1}\sum_{k=1}^K \exp(80\mu_k^\top z)\right]+C,\qquad z\in S^{511},\label{eq:real_spherical_potential}\\
\mathcal L f&=-\langle\nabla_S U,\nabla_S f\rangle+D\Delta_S f .\label{eq:real_spherical_generator}
\end{align}
The spherical gradient and Laplace--Beltrami operator give reversible density proportional to $\exp(-U/D)$ relative to spherical volume. All calculations retain the 512 ambient coordinates.

\begin{figure}[!htbp]
\centering
\includegraphics[width=\linewidth]{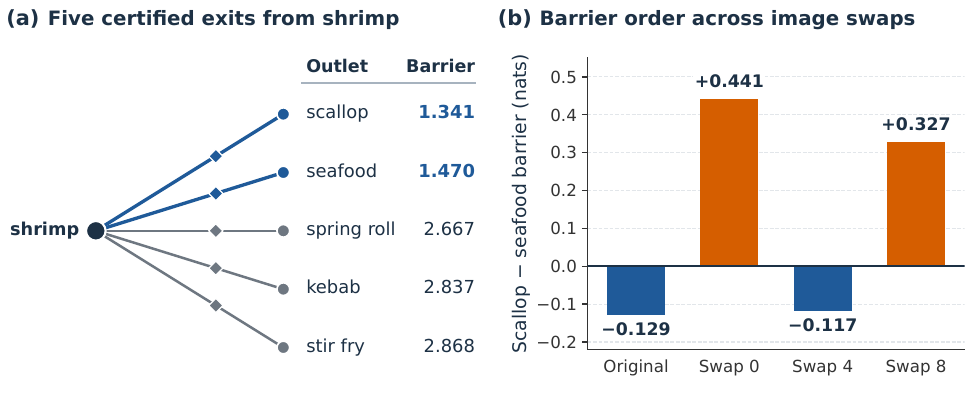}
\caption{\textbf{Direct exits from the \emph{shrimp} basin.}
(a)~Five certified saddle-mediated direct exits (outlets) computed in the full 512D CLIP space without dimensionality reduction. The schematic layout displays connectivity. Diamonds mark saddles and labels give the computed source-side barriers in nats.
(b)~The \emph{scallop} minus \emph{seafood} barrier difference changes sign under single-image prototype replacements 0 and 8 and retains its sign under replacement 4. Near-tied barriers can thus change order despite $90.08\%$ concept retention across the replacement study.}
\label{fig:real_local_geometry}
\end{figure}

\paragraph{From modes to direct exits.}
Descent from 3,708 prototype and validation-image starts identifies 1,847 minima with positive definite 511-dimensional tangent Hessians (smallest certified eigenvalue bound $0.7428$). Transport-aware matching retains 1,667 mode identities in at least eight of nine single-image replacements. These modes cover $1{,}670/1{,}854$ concepts ($90.08\%$). A bounded saddle search certifies 55 distinct basin pairs by tracing both descending branches of each index-one saddle. Figure~\ref{fig:real_local_geometry} shows five certified direct-exit destinations (hereafter, \emph{outlets}) from \emph{shrimp}.

\paragraph{First exits within a finite window.}
At $D=0.1390535063$ each path starts at the certified \emph{shrimp} minimum. Deterministic spherical descent labels basins. Let $\tau_h$ be the first grid-observed departure and $J$ its destination. Averaging the event $u<\tau_h\le u+T$ over uniform preparation ages $u\in[u_0,u_1]$ gives
\begin{equation}
q_j=\mathbb E[g_W(\tau_h)\mathbf 1\{J=j\}],\qquad
g_W(t)=\frac{[\min(u_1,t)-\max(u_0,t-T)]_+}{u_1-u_0}.
\label{eq:real_time_averaged_event}
\end{equation}
Here $g_W(\infty)=0$, $[u_0,u_1]=[0.1258056641,0.1509667969]$ and $T=0.01259765625$. Causal defensive importance weights recover unguided event contributions from guided paths without clipping, resampling or self-normalization. We analyze 768 primary paths at $h=3.0517578125\times10^{-6}$ and 256 independent refinement paths at $h/2$ separately.

\begin{table}[!htbp]
\centering
\caption{\textbf{Finite-window first-exit accounting from the \emph{shrimp} basin in 512D CLIP space.} Each outlet is a destination. The estimate $q_j$ gives its unnormalized event mass in Eq.~(\ref{eq:real_time_averaged_event}). Positive rows count paths with nonzero contributions. Event ESS is the effective sample size of those weighted contributions. Zeros denote no observed contribution.}
\label{tab:real_representation_outlets}
\small
\begin{tabular}{lrrr}
\toprule
Outlet & $q_j$ estimate & Positive rows & Event ESS \\
\midrule
kebab & $0$ & $0$ & $0$ \\
stir fry & $0$ & $0$ & $0$ \\
spring roll & $7.0270\times10^{-6}$ & $1$ & $1.00$ \\
scallop & $0.0078967$ & $128$ & $66.45$ \\
seafood & $0.0040683$ & $117$ & $52.92$ \\
calamari & $0.0044994$ & $18$ & $12.87$ \\
Other catalogued exit & $0.0021762$ & $4$ & $3.51$ \\
\bottomrule
\end{tabular}
\end{table}

The visual landscape independently establishes that nondegenerate attractors and their saddle connections can be certified in a learned 512D embedding. For this fixed start and window, the \emph{scallop} and \emph{seafood} masses in Table~\ref{tab:real_representation_outlets} have nominal family intervals $[0.0056787,0.0101147]$ and $[0.0027756,0.0053611]$. Their log mass ratio favors \emph{scallop} at $0.6632$ $[0.2218,1.1046]$. Paired fine-minus-coarse changes are $-0.00532$ $[-0.02044,0.00981]$ and $-0.01186$ $[-0.02382,0.00011]$ in the two panels. Both shifts are below $0.012$ in magnitude, with both intervals inside the prespecified $\pm0.15$ margin.
\FloatBarrier

\clearpage
\section{Language Landscapes and Human First Responses}
\label{app:hp4_real_language}

\subsection{Disjoint Text Halves and Representation Geometry}
\label{app:hp4_corpus}

We deduplicated 29,566 WikiText-103 articles by normalized body text, excluding titles. SHA256 parity split the 29,113 unique bodies into disjoint halves of 14,566 and 14,547, with zero overlap after context selection. Both landscapes use these halves.

\paragraph{Contextual geometry.}
For RoBERTa-base layers 9--11 we retained at most three occurrences per article and 256 per half per word, requiring at least 32 in each half. In 24 principal components the 4,884 equally weighted kernels with covariance shrinkage from Section~\ref{sec:real_24d_sde} yield 4,103 certified minima (minimum Hessian eigenvalue $0.01662$). Crossing the halves used for projection and field estimation gives four views. All ten pilot connections (five for \texttt{authorities}, three for \texttt{solve}, two for \texttt{think}) pass the index-one saddle and two-branch tests in every view. The additional \texttt{solve} connections to \texttt{describe} and \texttt{dismiss} also pass in all four views and the full field.

\paragraph{Co-occurrence geometry.}
For unit FastText300 centers, we weighted contexts at distances one to five on either side by smooth inverse frequency and inverse distance. Of 4,884 kernels, 4,881 met the split-half reliability criterion and three used the prespecified fallback. Each covariance has 24 orthonormal shape axes above an isotropic floor ($\sigma_0^2=0.0243530341$, maximum spike-to-floor ratio $2.5$ at the middle scale). Woodbury and determinant identities give exact quadratic forms and log determinants. Median leading-axis absolute cosine was $0.88713$ across halves for the same word versus $0.24666$ for 8,192 different-word pairs. Median top-24 Grassmann overlaps were $0.55808$ and $0.36784$.

\paragraph{Development retrieval diagnostic.}
Of 1,784 valid first responses, 1,064 met the vocabulary filter. Cosine retrieval placed 188 in the top 50 in 24D, 532 in 768D after removing three common directions and 662 with FastText300. We therefore use 24D for direct simulation and 300D for lexical prediction.

\subsection{Certified 300D Barriers and Predictive Ablations}
\label{app:hp4_bridge}

For 60 cues with 12 candidates each and weights proportional to $f_w^{0.5}$, 477 of 720 directed pairs pass strict certification. Each has a positive source barrier, an index-one saddle and two descent branches reaching the specified endpoints (root tolerance $10^{-9}$, curvature margin $10^{-5}$). Independent full-kernel checks on 18 full-field edges and five per control agree within $1.20\times10^{-11}$ on the negative Hessian eigenvalue.

\begin{figure}[!htbp]
\centering
\includegraphics[width=\linewidth]{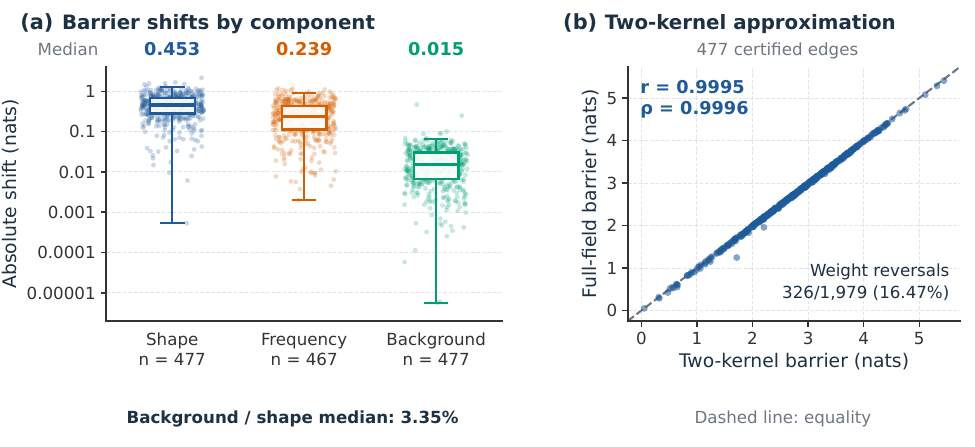}
\caption{\textbf{Source barriers on certified 300D connections.} Each comparison uses edges certified under both constructions. Absolute changes in the source barrier isolate the effects of covariance shape, frequency weighting and the other mixture components. The scatter compares barriers in the weighted two-kernel and full fields on the same 477 directed edges.}
\label{fig:hp4_300d_geometry_bridge}
\end{figure}

For each contrast in Table~\ref{tab:hp4_geometry_summary}, Figure~\ref{fig:hp4_300d_geometry_bridge} compares absolute shifts on shared edges. Anisotropy shifts barriers by a median $0.45275$ nats (477 edges), frequency weighting by $0.23902$ (467) and the remaining 4,882 kernels by $0.01518$ (477). Weighting reverses 326 of 1,979 within-source orderings ($16.47\%$). Weighted two-kernel and full barriers correlate at $0.999488$ (Pearson) and $0.999602$ (Spearman).

\paragraph{Exploratory saddle-augmented comparison on development cues.}
Of 2,029 valid responses, 392 fell on common support. Requiring five per cue retained 347 responses from 30 of 60 cues (20 reciprocal-pair units), below the prespecified 40-cue minimum. Adding FW or EK with a nonnegative curvature coefficient to the static covariance score changed mean NLL by $+0.00445$ nats $[+0.00059,+0.00982]$ in either case. Allowing either sign gave $-0.02192$ $[-0.08070,+0.03632]$. These paired 95\% intervals show no established gain from explicit saddles. The broader holdout tests the covariance score.

\subsection{Direct Exits at Multiple Noise Levels in 24D}
\label{app:hp4_sde}

We track 14 certified direct exits (outlets) for \texttt{authorities}, 15 for \texttt{solve} and 11 for \texttt{think}. In increasing nominal $q$ order, the respective $D$ values are $(1.97237,1.40884,1.09576)$, $(1.16125,0.82947,0.64514)$ and $(0.65259,0.46614)$. Expanding the \texttt{solve} spectrum at fixed $D$ gives effective $B_1/D$ values $2.8442,3.9819,5.1196$.

\begin{table}[!htbp]
\centering
\caption{\textbf{Formal multi-noise SDE evaluation on the 24D landscape.}}
\label{tab:hp4_a2_sde_formal}
\small
\setlength{\tabcolsep}{4.5pt}
\resizebox{\textwidth}{!}{%
\begin{tabular}{lrrrrllll}
\toprule
Cue & $q$ & $N_F/N_C$ & Censored & OTHER & $\Delta$KL [95\% CI] & $\mathrm{TVD}_{\mathrm{FW}}/\mathrm{TVD}_{\mathrm{EK}}$ & Log-odds [95\% CI] & CRN residence gap \\
\midrule
authorities & 3.0 & 1,024 / 256 & 0.20\% & 35.06\% & $-0.3483\ [-0.4371,\,-0.2577]$ & 0.4389 / 0.2057 & \shortstack[l]{Main $1.633\ [1.324,\,1.995]$\\Cluster $1.348\ [1.118,\,1.604]$} & 0.2301\% \\
authorities & 4.2 & 1,024 / 256 & 1.95\% & 26.66\% & $-0.4371\ [-0.5275,\,-0.3438]$ & 0.4742 / 0.1814 & \shortstack[l]{Main $1.296\ [1.032,\,1.601]$\\Cluster $1.196\ [0.982,\,1.430]$} & 0.0140\% \\
authorities & 5.4 & 1,024 / 256 & 0.39\% & 25.88\% & $-0.6691\ [-0.7539,\,-0.5830]$ & 0.5341 / 0.1307 & \shortstack[l]{Main $1.487\ [1.205,\,1.813]$\\Cluster $1.249\ [1.037,\,1.477]$} & 0.0180\% \\
\addlinespace[3pt]
solve & 3.0 & 1,024 / 256 & 0.78\% & 61.13\% & $0.0484\ [-0.1325,\,0.2218]$ & 0.2604 / 0.4149 & $0.200\ [-0.096,\,0.498]$ & 0.0403\% \\
solve & 4.2 & 1,024 / 256 & 1.07\% & 45.41\% & $-0.2804\ [-0.4107,\,-0.1542]$ & 0.2533 / 0.2042 & $-0.381\ [-0.639,\,-0.129]$ & 0.0046\% \\
solve & 5.4 & 512 / 128 & 0.59\% & 35.35\% & $-0.2616\ [-0.3992,\,-0.1327]$ & 0.2252 / 0.1185 & $-1.051\ [-1.469,\,-0.698]$ & 0.0075\% \\
\addlinespace[3pt]
think & 3.0 & 512 / 128 & 1.17\% & 18.95\% & $-0.0458\ [-0.0954,\,0.0032]$ & 0.1621 / 0.1155 & $0.751\ [0.516,\,1.005]$ & 0.9462\% \\
think & 4.2 & 512 / 128 & 1.56\% & 12.89\% & $-0.0471\ [-0.0818,\,-0.0127]$ & 0.1152 / 0.0575 & $1.074\ [0.849,\,1.321]$ & 0.0004\% \\
\bottomrule
\end{tabular}%
}
\par\smallskip
\begin{minipage}{\linewidth}\footnotesize
Censoring and OTHER use all Fine releases. KL and TVD are conditioned on certified exits. $\Delta\mathrm{KL}=\mathrm{KL}_{\mathrm{EK}}-\mathrm{KL}_{\mathrm{FW}}$. Odds and KL use Fine release-bootstrap intervals. The residence gap uses the same-slot CRN subset.
Six of eight prespecified gates pass; the two unmet endpoint checks are the \emph{think} lower-noise Wilson odds interval and the \emph{solve} high-noise Bonferroni 97.5\% interval $[-0.1343,\,0.5434]$ spanning zero. Independent CPU verification matched the archived mode and status for all 8,236 exits.
\end{minipage}
\end{table}

\paragraph{Numerical verification.}
Euler--Maruyama uses $h=0.0005$ (Fine, primary) and $0.001$ (Coarse) with common random numbers for matched releases. Conservative gradient descent with delayed local Newton refinement and deferred batched basin verification produced one stalled Fine confirmation over 136,645,667 integration steps in eight cells. Of 6,656 Fine and 1,664 Coarse releases, 6,594 and 1,642 exited, leaving 62 and 22 censored. Independent double-precision CPU checks matched all 8,236 exit modes and statuses. Independent weighted least squares (WLS) estimates agreed within $2.98\times10^{-14}$. Paired labels matched in 1,645 of 1,664 cases, grouping unknown destinations (Table~\ref{tab:hp4_a2_sde_formal}).

\paragraph{Prespecified tests.}
Six of eight preregistered checks passed. The four numerical checks covered preflight, finite states, censoring (maximum Fine $1.953125\%$, threshold $5\%$) and grid agreement (peak residence gap $0.9462\%$, tolerance $15\%$). Using 10,000 bootstrap resamples of releases, we find that \texttt{authorities} reverses the FW prediction at all three levels. Both \texttt{administration} versus \texttt{leaders} and the clusters adding \texttt{organization} and \texttt{government}, respectively, have positive lower 95\% bounds. The main slope is $-0.316$ $[-1.443,+0.782]$ versus FW $-2.033$, with intercept $1.680$ $[0.876,2.524]$. \par For \texttt{solve}, wide (\texttt{cure}, \texttt{meet}, \texttt{fill}, \texttt{settle}) versus narrow (\texttt{remove}, \texttt{relieve}) log odds have WLS slope $-1.798$ $[-2.506,-1.121]$ in $1/D$. The intercept $1.764$ exceeds FW $0.447$ by $1.317$ $[0.518,2.153]$.

Two asymptotic endpoint checks remain unmet under the strict all-eight-gate criterion. For \texttt{solve}, the 97.5\% Bonferroni interval spans zero at $q=3.0$ ($[-0.1343,+0.5434]$) and is negative at $q=5.4$ ($[-1.5331,-0.6388]$). For \texttt{think}, both EK total variation distances are below $0.2$. The 95\% Wilson interval for \texttt{know}/\texttt{guess} log odds at $q=3.0$ includes EK $0.9323$ but excludes FW $1.0762$ ($[0.5118,0.9958]$). At $q=4.2$, $[0.8436,1.3106]$ lies below both EK $1.3628$ and FW $1.5067$.

\paragraph{Spectrum and residence times.}
At $q=3.0$, the same \texttt{solve} paths give $\Delta\mathrm{KL}=+0.0484$ $[-0.1325,+0.2218]$ on 15 outlets and $-0.0852$ $[-0.2911,+0.1124]$ on 13. Both intervals span zero. Noise averages are $-0.1645$ and $-0.2282$, respectively. Off-spectrum exits (\texttt{OTHER}) comprise $35.56\%$--$61.61\%$ of \texttt{solve} exits. Table~\ref{tab:hp4_a2_sde_formal} uses all Fine releases, including censored paths. Fine residence times span $2.18$--$23.35$ times the nominal EK means across cells, separating choice from clock calibration at finite noise.

\subsection{Frozen Scores and One-Shot Human Evaluation}
\label{app:hp4_holdout}

Five-fold development cross-validation covered 4,139 of 6,732 valid first responses to 200 cues in 100 reciprocal pairs. Relative to cosine and frequency, covariance scoring changed cue-mean NLL by $-0.17353$ nats $[-0.21851,-0.13183]$. We froze both scores after refitting on all development cues.

For unit centers let $x_{cw}=v_c^\top v_w$, $\ell_w=\log f_w$, $\delta=v_c-v_w$, $M_{cw}=-\tfrac12\delta^\top\Sigma_w^{-1}\delta$ and $L_w=-\tfrac12\log\det(\Sigma_w/\sigma_0^2)$. With target covariance $\Sigma_w$, the scores below show four decimal places. Full double-precision weights are archived.\footnote{In term order, the stored weights are $(16.540705638682947,\,\allowbreak 0.4617465186166048)$ and $(1.4720611217728483,\,\allowbreak 0.4784770538326831,\,\allowbreak 0.48152434998336563,\,\allowbreak -0.36618495278310514)$.}
\[
\begin{aligned}
s_0(c,w)&\simeq 16.5407\,x_{cw}+0.4617\,\ell_w,\\
s_1(c,w)&\simeq 1.4721\,x_{cw}+0.4785\,\ell_w+0.4815\,M_{cw}-0.3662\,L_w .
\end{aligned}
\]
Both softmax models exclude each cue and its WordNet relatives from 3,797 words. NLL weights cues equally after averaging over scoreable responses. Relative perplexity reduction is $1-\exp(\Delta\mathrm{NLL})$.

\paragraph{Holdout.}
The reserved test roster includes 55,863 new participants and 787 cues (unseen in H1/H2, reused in H3). Of 52,383 responses, 51,797 were valid and 31,860 scoreable. All three contrasts pass (Figure~\ref{fig:hp4_300d_holdout_compact}, Table~\ref{tab:hp4_b4_human_holdout}). Mean changes are $-0.11954$, $-0.16235$ and $-0.16934$ nats (H3 pair-clustered interval $[-0.21155,-0.12998]$).

\begin{table}[!htbp]
\centering
\caption{\textbf{Frozen-model comparisons on three human first-response holdouts.}}
\label{tab:hp4_b4_human_holdout}
\small
\setlength{\tabcolsep}{4.5pt}
\resizebox{\textwidth}{!}{%
\begin{tabular}{lrllrrr}
\toprule
Model & Cue NLL & $\Delta$NLL [95\% CI] & PPL drop & Wilcoxon $p$ & Cue wins & Top-1 / Top-10 \\
\midrule
\multicolumn{7}{l}{\textbf{H1: Reserved test} (7,126/12,447 valid R1, 57.25\% coverage)} \\
FastText300 + Freq & 5.1696 & $0$ (ref.) & 0.0\% & --- & --- & 17.5\% / 47.9\% \\
\textbf{Champion Cov300} & 5.0501 & $-0.1195\ [-0.1566,\,-0.0847]$ & +11.3\% & $7.58\times 10^{-9}$ & 66.3\% & 16.5\% / 48.8\% \\
Mah300 SF + Freq & 5.0460 & $-0.1236\ [-0.1643,\,-0.0864]$ & +11.6\% & $2.67\times 10^{-8}$ & 65.2\% & 17.1\% / 48.2\% \\
FastText300 + Freq + Bhatt300 SF & 5.0517 & $-0.1179\ [-0.1612,\,-0.0767]$ & +11.1\% & $1.42\times 10^{-6}$ & 63.1\% & 17.2\% / 49.6\% \\
FastText300 + Freq + Bhatt300 WT & 5.0104 & $-0.1592\ [-0.2048,\,-0.1163]^{\dagger}$ & +14.7\% & $2.18\times 10^{-10}$ & 69.5\% & 17.2\% / 50.4\% \\
Bhatt300 SF + ModeDepth + ModeCurv  & 5.0545 & $-0.1151\ [-0.1581,\,-0.0738]^{\dagger}$ & +10.9\% & $1.47\times 10^{-6}$ & 62.6\% & 16.9\% / 49.9\% \\
WordNet + Freq & 7.2508 & $2.0812\ [1.9241,\,2.2394]^{\dagger}$ & -701.4\% & $1.85\times 10^{-31}$ & 1.1\% & 5.0\% / 17.1\% \\
FreqOnly & 8.0220 & $2.8524\ [2.6943,\,3.0119]^{\dagger}$ & -1632.9\% & $5.61\times 10^{-32}$ & 0.5\% & 0.0\% / 0.1\% \\
\addlinespace[4pt]
\multicolumn{7}{l}{\textbf{H2: Unseen multi-POS} (16,517/26,366 valid R1, 62.65\% coverage)} \\
FastText300 + Freq & 5.4881 & $0$ (ref.) & 0.0\% & --- & --- & 16.5\% / 42.0\% \\
\textbf{Champion Cov300} & 5.3257 & $-0.1623\ [-0.1870,\,-0.1380]$ & +15.0\% & $3.11\times 10^{-29}$ & 72.2\% & 17.5\% / 43.2\% \\
Mah300 SF + Freq & 5.3360 & $-0.1520\ [-0.1783,\,-0.1258]$ & +14.1\% & $4.29\times 10^{-24}$ & 68.8\% & 17.8\% / 43.2\% \\
FastText300 + Freq + Bhatt300 SF & 5.3281 & $-0.1600\ [-0.1887,\,-0.1318]$ & +14.8\% & $8.92\times 10^{-25}$ & 71.5\% & 16.9\% / 43.7\% \\
FastText300 + Freq + Bhatt300 WT & 5.3294 & $-0.1587\ [-0.1902,\,-0.1288]^{\dagger}$ & +14.7\% & $1.18\times 10^{-23}$ & 71.2\% & 17.4\% / 43.8\% \\
Bhatt300 SF + ModeDepth + ModeCurv  & 5.3169 & $-0.1712\ [-0.2011,\,-0.1423]^{\dagger}$ & +15.7\% & $8.17\times 10^{-27}$ & 72.0\% & 17.3\% / 43.8\% \\
WordNet + Freq & 6.9458 & $1.4578\ [1.3421,\,1.5709]^{\dagger}$ & -329.6\% & $2.56\times 10^{-59}$ & 9.5\% & 7.3\% / 22.9\% \\
FreqOnly & 7.8089 & $2.3209\ [2.2001,\,2.4399]^{\dagger}$ & -918.5\% & $6.82\times 10^{-67}$ & 2.2\% & 0.1\% / 1.7\% \\
\addlinespace[4pt]
\multicolumn{7}{l}{\textbf{H3: Cross-participant} (8,217/12,984 valid R1, 63.29\% coverage)} \\
FastText300 + Freq & 5.4977 & $0$ (ref.) & 0.0\% & --- & --- & 15.7\% / 41.6\% \\
\textbf{Champion Cov300} & 5.3284 & $-0.1693\ [-0.2046,\,-0.1366]$ & +15.6\% & $8.70\times 10^{-18}$ & 75.5\% & 16.9\% / 43.9\% \\
Mah300 SF + Freq & 5.3347 & $-0.1631\ [-0.1994,\,-0.1294]$ & +15.0\% & $1.21\times 10^{-15}$ & 74.0\% & 16.8\% / 43.5\% \\
FastText300 + Freq + Bhatt300 SF & 5.3306 & $-0.1672\ [-0.2078,\,-0.1307]$ & +15.4\% & $4.34\times 10^{-16}$ & 77.0\% & 16.8\% / 43.5\% \\
FastText300 + Freq + Bhatt300 WT & 5.3395 & $-0.1583\ [-0.1956,\,-0.1224]^{\dagger}$ & +14.6\% & $1.39\times 10^{-15}$ & 75.5\% & 17.4\% / 43.0\% \\
Bhatt300 SF + ModeDepth + ModeCurv & 5.3210 & $-0.1767\ [-0.2173,\,-0.1377]^{\dagger}$ & +16.2\% & $2.84\times 10^{-16}$ & 73.0\% & 17.4\% / 43.8\% \\
WordNet + Freq & 6.7526 & $1.2549\ [1.0958,\,1.4102]^{\dagger}$ & -250.7\% & $7.62\times 10^{-28}$ & 10.0\% & 9.7\% / 26.0\% \\
FreqOnly & 7.7603 & $2.2625\ [2.1025,\,2.4269]^{\dagger}$ & -860.7\% & $5.14\times 10^{-34}$ & 2.0\% & 0.0\% / 0.9\% \\
\bottomrule
\end{tabular}%
}
\par\smallskip
\begin{minipage}{\linewidth}\footnotesize
All models share the candidate set. NLL is cue-mean and in nats. Top-1 and Top-10 use scoreable R1. The reference is FastText300 + Freq. A negative perplexity drop denotes an increase.
$^\dagger$ Secondary comparisons derived from sealed cue-aggregate NLL differences. Nominal intervals use 10,000 cue-bootstrap resamples with two-sided Wilcoxon tests. Champion combines FastText300, Freq, Mah300 SF, and LogDet300 SF. The Bhatt300 SF + ModeDepth + ModeCurv model also includes FastText300 and Freq.
\end{minipage}
\end{table}

\paragraph{Feature contributions.}
Mahalanobis distance with frequency gives $\Delta\mathrm{NLL}$ of $-0.12362$, $-0.15203$ and $-0.16307$ nats on H1--H3. Adding the log determinant alone to cosine and frequency gives $-0.01440$ on H2 ($p=1.10\times10^{-4}$). The shared-floor Bhattacharyya model with curvature assigns zero weight to depth. \par The weighted Bhattacharyya extension gives $-0.15921$ on H1. Top-10 improves throughout for the primary model, while H1 Top-1 shifts by $-1.02$~pp. It wins on 91/100 H2 and 41/43 H3 verb cues. H1 has no verb-only cues (Table~\ref{tab:hp4_b4_pos_breakdown}).

\begin{table}[!htbp]
\centering
\caption{\textbf{Human first-response prediction by frozen WordNet part of speech.}}
\label{tab:hp4_b4_pos_breakdown}
\small
\setlength{\tabcolsep}{4.5pt}
\resizebox{\textwidth}{!}{%
\begin{tabular}{llrrrrllr}
\toprule
Panel & Part of speech & Cues & Scoreable R1 & Baseline NLL & Champion NLL & $\Delta$NLL [95\% CI] & Wilcoxon $p$ & Cue wins \\
\midrule
H1 & Verb & 0 & 0 & --- & --- & --- & --- & --- \\
H1 & Multi-POS & 122 & 4,757 & 5.2237 & 5.0760 & $-0.1477\ [-0.1959,\,-0.1017]$ & $4.33\times 10^{-8}$ & 68.9\% \\
H1 & Noun only & 65 & 2,369 & 5.0681 & 5.0014 & $-0.0667\ [-0.1217,\,-0.0140]$ & $0.0293$ & 61.5\% \\
H1 & Adjective / adverb & 0 & 0 & --- & --- & --- & --- & --- \\
\addlinespace[3pt]
H2 & Verb & 100 & 4,225 & 5.8964 & 5.6262 & $-0.2702\ [-0.3175,\,-0.2255]$ & $5.02\times 10^{-16}$ & 91.0\% \\
H2 & Multi-POS & 100 & 3,842 & 5.8282 & 5.6756 & $-0.1525\ [-0.2097,\,-0.1006]$ & $1.23\times 10^{-6}$ & 69.0\% \\
H2 & Noun only & 100 & 4,431 & 5.0986 & 4.9838 & $-0.1148\ [-0.1625,\,-0.0680]$ & $7.57\times 10^{-5}$ & 64.0\% \\
H2 & Adjective / adverb & 100 & 4,019 & 5.1290 & 5.0172 & $-0.1118\ [-0.1557,\,-0.0703]$ & $4.58\times 10^{-6}$ & 65.0\% \\
\addlinespace[3pt]
H3 & Verb & 43 & 1,796 & 5.5715 & 5.2566 & $-0.3148\ [-0.3812,\,-0.2511]$ & $9.78\times 10^{-12}$ & 95.3\% \\
H3 & Multi-POS & 66 & 2,804 & 5.6000 & 5.4849 & $-0.1151\ [-0.1698,\,-0.0629]$ & $3.43\times 10^{-4}$ & 66.7\% \\
H3 & Noun only & 45 & 1,866 & 5.4476 & 5.2848 & $-0.1628\ [-0.2586,\,-0.0792]$ & $3.34\times 10^{-4}$ & 68.9\% \\
H3 & Adjective / adverb & 46 & 1,751 & 5.3312 & 5.2136 & $-0.1176\ [-0.1690,\,-0.0645]$ & $7.84\times 10^{-5}$ & 76.1\% \\
\bottomrule
\end{tabular}%
}
\par\smallskip
\begin{minipage}{\linewidth}\footnotesize
All NLLs are cue means on shared candidates. POS-stratified intervals and tests are nominal. Dashes denote strata without eligible cues.
\end{minipage}
\end{table}

\subsection{Data Governance and Artifact Integrity}
\label{app:hp4_integrity}

We evaluated authorized first responses once without refitting or tuning. \texttt{SWOW-EN18.zip}, individual records and second and third responses (R2/R3) remain permanently sealed and excluded from the public paper and reproduction package. The reproducibility archive stores the code and SHA256 checksums of all public summaries and the figure and table manifest.
\FloatBarrier
\end{document}